\documentclass{article} % For LaTeX2e
\usepackage{iclr2027_conference,times}

\usepackage{amsmath,amsfonts,bm}

\def\eqref#1{equation~\ref{#1}}
\def\1{\bm{1}}

\DeclareMathAlphabet{\mathsfit}{\encodingdefault}{\sfdefault}{m}{sl}
\SetMathAlphabet{\mathsfit}{bold}{\encodingdefault}{\sfdefault}{bx}{n}

\usepackage{hyperref}
\usepackage{url}
\usepackage{graphicx}
\usepackage{amsmath}
\usepackage{multirow}
\usepackage{threeparttable}
\usepackage{makecell}
\usepackage{wrapfig}
\usepackage{pifont}
\usepackage{xcolor}
\usepackage{booktabs}
\usepackage[most]{tcolorbox}

\definecolor{b}{rgb}{0,0,0}

\newcommand{\apptocsection}[2]{%
  \noindent\hyperref[#2]{\bfseries #1}\hfill\hyperref[#2]{\bfseries\pageref{#2}}%
  \par\vspace{0.45em}%
}
\newcommand{\apptocsubsection}[2]{%
  \noindent\hspace{2.15em}\hyperref[#2]{#1}\dotfill\hyperref[#2]{\pageref{#2}}%
  \par\vspace{0.15em}%
}
\newcommand{\printappendixtoc}{%
  \begin{center}{\Large\bfseries Appendix}\end{center}%
  \vspace{0.75em}%
  \apptocsection{A\hspace{0.75em}Aspect Definition}{app:aspect-definition}%
  \apptocsection{B\hspace{0.75em}Prompt Templates}{app:prompt-templates}%
  \apptocsubsection{B.1\hspace{0.45em}Aspect Selection Prompt}{app:aspect-selection-prompt}%
  \apptocsubsection{B.2\hspace{0.45em}Description Extraction Prompt}{app:description-extraction-prompt}%
  \apptocsubsection{B.3\hspace{0.45em}Reasoner and Filter Prompt}{app:reasoner-filter-prompt}%
  \apptocsubsection{B.4\hspace{0.45em}Perceiver Prompt}{app:perceiver-prompt}%
  \apptocsubsection{B.5\hspace{0.45em}Answer-preserving SFT Prompt}{app:answer-preserving-sft-prompt}%
  \apptocsubsection{B.6\hspace{0.45em}Judging Prompt}{app:judging-prompt}%
  \apptocsection{C\hspace{0.75em}\textcolor{b}{Unified MCQ Evaluation with a Shared Reasoner}}{app:unified-mcq}%
  \apptocsection{D\hspace{0.75em}Using Different Perceiver in PERE}{app:different-perceiver}%
  \apptocsection{E\hspace{0.75em}Using Different Reasoner in PERE}{app:different-reasoner}%
  \apptocsection{F\hspace{0.75em}Ablation Study on Data Strategy}{app:ablation-data}%
  \apptocsection{G\hspace{0.75em}Reward Curves in QRPO}{app:reward-curves}%
  \apptocsection{H\hspace{0.75em}Aspect Selection Accuracy and Description Quality}{app:aspect-accuracy}%
  \apptocsection{I\hspace{0.75em}Experiment on Long Audio}{app:long-audio}%
  \apptocsection{J\hspace{0.75em}\textcolor{b}{Latency and Tokens per Query}}{app:latency-tokens}%
  \apptocsection{K\hspace{0.75em}Case Study}{app:case-study}%
  \apptocsubsection{K.1\hspace{0.45em}Query-Oriented Aspect Selection}{app:case-study-aspect}%
  \apptocsubsection{K.2\hspace{0.45em}Comparison with Implicit and Query-Agnostic Perception}{app:case-study-comparison}%
  \apptocsubsection{K.3\hspace{0.45em}Error Analysis}{app:case-study-error}%
  \apptocsection{L\hspace{0.75em}Limitations}{app:limitations}%
  \apptocsection{M\hspace{0.75em}The Use of Large Language Models}{app:llm-use}%
  \vspace{1.25em}%
}

\lstdefinestyle{promptstyle}{
  basicstyle=\small\rmfamily,
  breaklines=false,
  showstringspaces=false,
  columns=fullflexible,
  keepspaces=true,
  literate=
    {\{question\}}{{\fontfamily{pcr}\selectfont\{question\}}}{10}
    {\{query\}}{{\fontfamily{pcr}\selectfont\{query\}}}{7}
    {\{choices\}}{{\fontfamily{pcr}\selectfont\{choices\}}}{9}
    {\{answer\}}{{\fontfamily{pcr}\selectfont\{answer\}}}{8}
    {\{gt_answer\}}{{\fontfamily{pcr}\selectfont\{gt\_answer\}}}{11}
    {\{aspects\}}{{\fontfamily{pcr}\selectfont\{aspects\}}}{9}
    {\{reasoning\}}{{\fontfamily{pcr}\selectfont\{reasoning\}}}{11}
    {\{description\}}{{\fontfamily{pcr}\selectfont\{description\}}}{13}
    {\{cot\}}{{\fontfamily{pcr}\selectfont\{cot\}}}{5}
    {\{o_1\}}{{\fontfamily{pcr}\selectfont\{o\_1\}}}{5}
    {\{o_2\}}{{\fontfamily{pcr}\selectfont\{o\_2\}}}{5}
    {\{o_3\}}{{\fontfamily{pcr}\selectfont\{o\_3\}}}{5}
    {\{o_4\}}{{\fontfamily{pcr}\selectfont\{o\_4\}}}{5}
    {\{meta_info\}}{{\fontfamily{pcr}\selectfont\{meta\_info\}}}{11}
    {_}{{\_}}1,
  moredelim=[is][\color{blue!70!black}]{@}{@},
}

\newtcblisting{promptbox}[1]{
  enhanced,
  breakable,
  colback=gray!4,
  colframe=gray!55,
  boxrule=0.4pt,
  arc=2.5pt,
  title=#1,
  fonttitle=\small\bfseries\sffamily,
  coltitle=white,
  colbacktitle=gray!65!black,
  left=6pt,
  right=6pt,
  top=4pt,
  bottom=4pt,
  listing only,
  listing style=promptstyle,
}

\newtcolorbox{casebox}[1]{
  enhanced,
  breakable,
  colback=gray!4,
  colframe=gray!55,
  boxrule=0.4pt,
  arc=2.5pt,
  title=#1,
  fonttitle=\small\bfseries\sffamily,
  coltitle=white,
  colbacktitle=gray!65!black,
  left=6pt,
  right=6pt,
  top=4pt,
  bottom=4pt,
}

\newcommand{\casefield}[2]{\noindent\textbf{#1}\ #2\par\vspace{0.35em}}
\newcommand{\casefieldindent}[2]{%
  \noindent\hspace{1.5em}%
  \parbox[t]{\dimexpr\linewidth-1.5em\relax}{%
    \textbf{#1}\ #2%
  }%
  \par\vspace{0.35em}%
}
\newcommand{\caseoptions}[2]{%
  \noindent\textbf{#1}\par\vspace{0.15em}%
  \begingroup\leftskip=1.5em\relax
  #2\par
  \endgroup\vspace{0.35em}%
}
\newcommand{\casebreak}{\par\vspace{1.0em}}

\title{Query-Oriented and Reasoning-Aware Perception for Versatile Speech Understanding}

\author{Weidong Chen, Yayue Deng, Rongjie Huang, Jiankun Zhao, Yuanyuan Wang,\\
\bf Helen M. Meng, Xixin Wu\thanks{Corresponding author. Email: \texttt{wuxx@se.cuhk.edu.hk}}\\[0.6em]
The Chinese University of Hong Kong\\
}

\iclrfinalcopy % Uncomment for camera-ready version, but NOT for submission.
\begin{document}

\maketitle
\lhead{}
\renewcommand{\headrulewidth}{0pt}

\begin{abstract}

Existing speech understanding systems rely on either implicit speech perception or query-agnostic speech perception, lacking the consideration of the relationship between perception and reasoning. What to perceive depends on the reasoning, while reasoning builds upon perceived information. To address this issue, we propose Query-oriented and Reasoning-aware Perception Optimization (QRPO), a reinforcement learning algorithm that trains a Perceiver to first determine what should be perceived for answering the query and then generate a reasoning-aware description for the perceived information. A Reasoner, which can be instantiated with arbitrary off-the-shelf large language model, performs downstream reasoning based on the description to generate the final response. The correctness of the response is further used as a reward signal to encourage the Perceiver to learn how to describe speech in a way that better supports downstream reasoning. We name the resulting PErceiver-REasoner framework PERE. Experimental results on the MMAU, MMSU, MMAR, and AIR-Bench benchmarks demonstrate that PERE achieves significant gains on speech understanding performance. Furthermore, PERE achieves state-of-the-art results under a more realistic open-ended setting where only the speech and query are provided without candidate answer options.

\end{abstract}

\section{Introduction}

Driven by the rapid advancement of large language models (LLMs)~\citep{gpt,gpt4,qwen3}, speech language models (SLMs) have achieved remarkable progress in recent years. Specifically, a growing body of SLMs~\citep{qwen2audio,salmonn-omni,ltu,gama,audioflamingo} combines audio encoders with powerful language backbones, enabling a unified model to perform a wide range of tasks, including speech recognition, audio captioning, and spoken question answering. More recently, the emergence of reasoning-oriented LLMs~\citep{deepseekr1,grpo} has inspired a new wave of research on speech reasoning~\citep{audioreasoner, audiothinker, audideepthinker} and speech agents~\citep{streamrag,VoxMind}, which seek to integrate speech perception and reasoning to tackle increasingly complex tasks.

\begin{figure}[t]
\centering
\includegraphics[width=\linewidth]{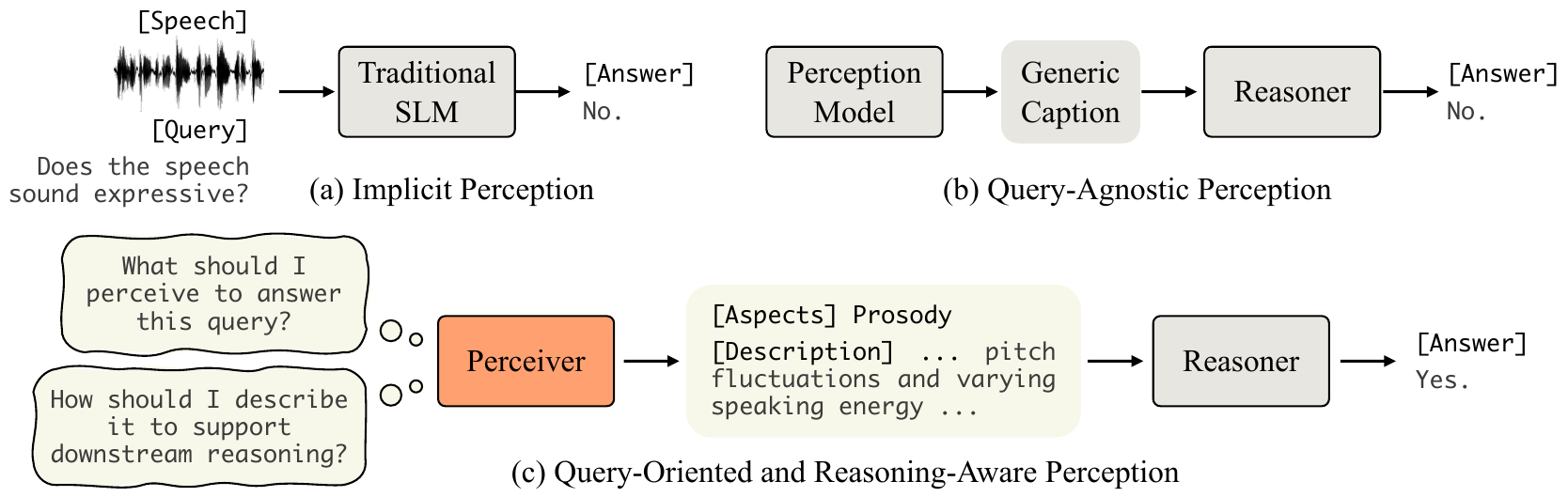}
\caption{Comparison of speech perception paradigms. (a) Implicit perception in direct-response SLMs. (b) Explicit perception via query-agnostic perception modules. (c) Query-oriented and reasoning-aware perception in the proposed PERE. We omit the inputs in (b) and (c) for simplicity.}
\label{fig:introduction}
\end{figure}

Despite these advances, the way existing SLMs handle speech perception remains fundamentally limited. As illustrated in Figure~\ref{fig:introduction}(a), most existing SLMs perform implicit speech perception and directly generate the final response~\citep{qwen2audio,stepaudio2,chen2026gogo}. While efficient, the entangled perception and reasoning process makes it difficult to inspect what information has been perceived and how it contributes to the final response. An alternative line of research, shown in Figure~\ref{fig:introduction}(b), introduces a separate perception module to explicitly generate descriptions of the speech signal~\citep{bagpiper,audioentailment,audiomind}. However, this perception process is query-agnostic, generating generic descriptions without considering what information is required for the current query, and thus often failing to capture the evidence most relevant to answering it. 
More fundamentally, speech perception and reasoning should not be treated as independent processes. Rather, they are intrinsically coupled: what should be perceived is determined by the information required for reasoning, while the effectiveness of reasoning ultimately depends on the quality and relevance of the perceived information~\citep{gou2025reasoning,gog}.

To address these limitations, we propose a modular PErceiver-REasoner framework called PERE. As illustrated in Figure~\ref{fig:introduction}(c), a Perceiver is responsible for determining what information should be perceived for answering the given query and how the perceived information should be described to best support downstream reasoning. A Reasoner, which can be instantiated with arbitrary off-the-shelf LLM, then performs reasoning over the perceived information to generate the final response. To train the Perceiver, we introduce Query-Oriented and Reasoning-Aware Perception Optimization (QRPO), a reinforcement learning algorithm that aligns speech perception with the requirements of downstream reasoning. QRPO incorporates an aspect selection reward that encourages the Perceiver to dynamically select query-relevant perception aspects, as well as a response reward that uses the correctness of the final answer as reward signals for perception and description quality optimization. As a result, the Perceiver learns not only to identify the information most relevant to a query, but also to present it in a manner that maximally facilitates downstream reasoning.

Beyond the proposed PERE framework, we also revisit the evaluation paradigm for speech understanding. Most existing benchmarks adopt a multiple-choice question answering (MCQ) setting, where candidate answers are provided alongside the speech signal and the query~\citep{mmau,mmsu,mmar}. While convenient for calculating accuracy, candidate options often introduce semantic cues that enable models to partially rely on option matching rather than genuine speech perception and reasoning. Moreover, such a setting departs from real-world scenarios, where candidate answers are typically unavailable. To address this limitation, we complement conventional MCQ evaluation with an open-ended setting, in which models receive only the speech signal and the query, without access to candidate options. This setting places greater demands on both perception and reasoning, providing a more realistic and challenging evaluation protocol.

Our main contributions in this work are fourfold: (1) we propose PERE, a Perceiver-Reasoner framework that explicitly decouples perception from reasoning, with a plug-and-play reasoner that can be arbitrary off-the-shelf LLM; (2) we propose QRPO, a reinforcement learning algorithm that optimizes the Perceiver via a query-oriented aspect selection reward and a reasoning-aware response reward; (3) across the MMAU, MMSU, MMAR, and AIR-Bench benchmarks, PERE obtains significant gains in speech understanding performance; (4) we introduce a more realistic open-ended evaluation setting and show that PERE achieves state-of-the-art results under this setting.

\section{Related Work}

\subsection{Implicit Speech Perception}

To leverage the powerful understanding and reasoning abilities of LLMs, recent SLMs are typically constructed by augmenting pretrained LLMs with speech perception capabilities~\citep{qwen2audio,ltu,audioreasoner,stepaudior1,salmonn-omni}. For example, UALM~\citep{tian2026ualm} and DualSpeechLM~\citep{dualspeechlm} extend the vocabulary of the underlying LLM with speech-specific tokens to enable LLMs to perceive speech.
SALMONN-Omni~\citep{salmonn-omni} and Step-Audio 2~\citep{stepaudio2} project continuous speech representations into the LLM embedding space to achieve speech-text alignment. To improve the reasoning capabilities, research like Audio-CoT~\citep{audio-cot}, Audio-Reasoner~\citep{audioreasoner}, and Audio Flamingo 3~\citep{audioflamingo} adopt Chain-of-Thought (CoT) prompting~\citep{cot} to require SLMs to explicitly generate intermediate thinking process before producing the final response. However, these SLMs perform speech perception in an implicit manner, making it difficult to interpret the information they capture and to systematically optimize the perception process. In addition, due to the modality gap between speech and text~\citep{gap1,gap2}, adapting LLMs to process speech frequently compromises the reasoning capabilities inherited from the backbones.

\subsection{Explicit Speech Perception}

% Explicit speech perception typically produces comprehensive natural language descriptions of the speech signal before determining the final response. 
\textcolor{b}{Explicit speech perception typically involves first generating a natural language description of the speech signal, either through a cascaded module or within the same model, before producing the final response.}
For example, EmotionThinker~\citep{emotionthinker} generates prosody-aware descriptions of the speech signal to support emotion reasoning. Bagpiper~\citep{bagpiper} interprets audio clips through rich captions that capture essential semantic content to facilitate downstream understanding. Similarly, Audio-Mind~\citep{audiomind}, Caption-before-reason~\citep{audioentailment}, and EvA~\citep{eva} introduce a dedicated branch for acoustic evidence extraction before performing deductive reasoning. However, existing approaches to explicit speech perception are largely generic: they generate descriptions without awareness of the given query and are not explicitly optimized to support the subsequent reasoning. In contrast, recent studies in the vision and language domains have increasingly emphasized that perception should be conditioned on the downstream task rather than performed in a task-agnostic manner~\citep{vstar,viscot,deepeyes,gou2025reasoning,gog}. 
\textcolor{b}{Typically, RAPID~\citep{gou2025reasoning} first generates query-relevant image captions and then employs a frozen LLM to perform visual math reasoning.}
Nevertheless, this paradigm remains largely unexplored in the speech domain. To the best of our knowledge, our proposed PERE is the first work to bridge this gap.

\section{Methods}

\begin{figure}[h]
    \centering
    \includegraphics[width=\linewidth]{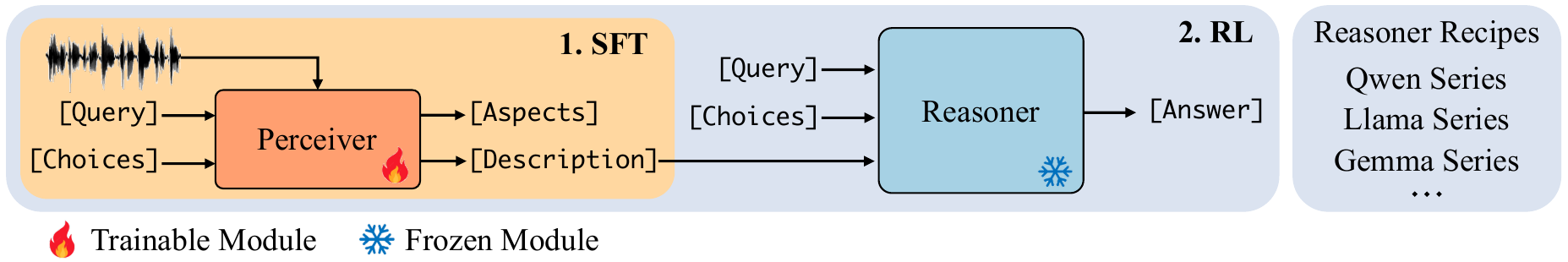}
    \caption{Overview of the PERE framework. Given an input speech, a user query, and optionally a set of candidate choices, the Perceiver first identifies the speech aspects most relevant to answering the query and then generates a reasoning-aware description that contains the corresponding evidence from the speech signal. The Reasoner subsequently takes the query, the optional candidate choices, and the description generated by the Perceiver as input, and performs reasoning to produce the final answer. Because the Reasoner operates exclusively on textual inputs, it can be instantiated with arbitrary off-the-shelf LLM and remains completely frozen throughout the framework.}
    \label{fig:framework}
\end{figure}

As illustrated in Figure~\ref{fig:framework}, PERE is a modular perceiver–reasoner framework comprising a trainable Perceiver and a frozen Reasoner. The key idea behind PERE is to train the Perceiver to perform query-oriented and reasoning-aware perception, enabling it to extract and describe speech evidence that is most relevant to the given query and downstream reasoning. To achieve this, the Perceiver is optimized through a two-stage training process consisting of supervised fine-tuning (SFT) followed by reinforcement learning (RL). In the following sections, we first introduce the training data curation pipeline and then describe the two-stage optimization procedure in detail.

\subsection{Data Curation}
\label{sec:data-curation}

\begin{figure}[t]
    \centering
    \includegraphics[width=\linewidth]{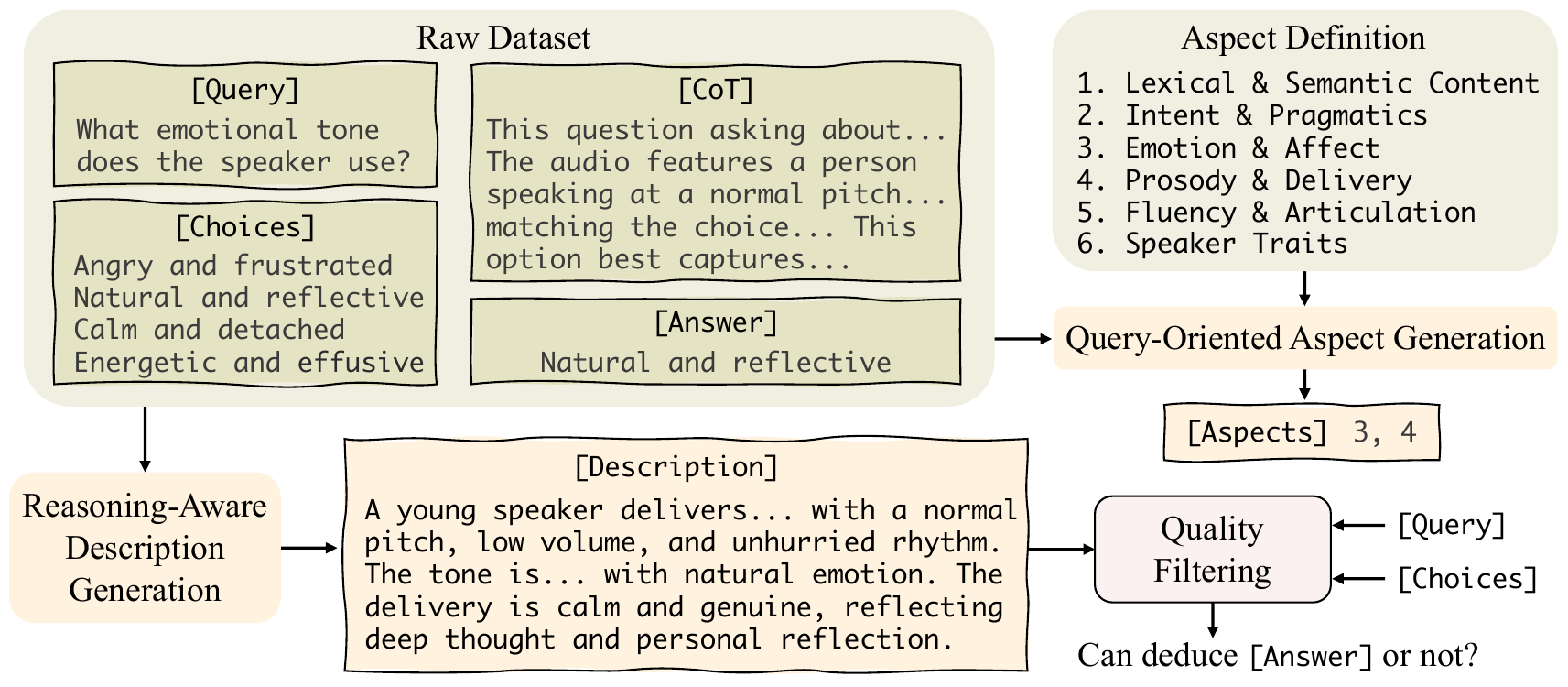}
    \caption{Overview of the training data curation pipeline.}
    \label{fig:data-curation}
\end{figure}

Our training data are derived entirely from AudioMCQ~\citep{AudioMCQ}, a large-scale audio multiple-choice question answering dataset. Since our focus is on speech understanding rather than general audio or music understanding, we restrict our data to the SpeechCraft~\citep{speechcraft} subset. Formally, let the source corpus be $\mathcal{D}_{\mathrm{src}} = \{(a_i, q_i, O_i, y_i, R_i)\}_{i=1}^{N}$, where $N$ is the number of samples in the source corpus, $a_i$ denotes the speech signal, $q_i$ the query, $O_i = \{c_{i,1}, c_{i,2}, c_{i,3}, c_{i,4}\}$ the candidate choices, $y_i \in \{1,2,3,4\}$ the ground-truth answer index, and $R_i$ the CoT annotation. As illustrated in Figure~\ref{fig:data-curation}, we augment each speech sample with a query-oriented aspect set and a reasoning-aware description to construct the training corpus $\mathcal{D}_{\mathrm{PERE}}$.

\subsubsection{Query-Oriented Aspect Generation}

We define a taxonomy of six perception aspects that cover the major perceptual dimensions of speech:
$\mathcal{A} = \{\alpha^{\mathrm{lex}}, \alpha^{\mathrm{int}}, \alpha^{\mathrm{emo}}, \alpha^{\mathrm{pro}}, \alpha^{\mathrm{flu}}, \alpha^{\mathrm{spk}}\}$,
corresponding to (1) \emph{Lexical \& Semantic Content}, (2) \emph{Intent \& Pragmatics}, (3) \emph{Emotion \& Affect}, (4) \emph{Prosody \& Delivery}, (5) \emph{Fluency \& Articulation}, and (6) \emph{Speaker Traits}. This taxonomy is grounded in established lines of speech processing research, which characterize the information conveyed by speech in terms of linguistic content, semantics, paralinguistic cues, and speaker-specific attributes~\citep{superb,paralinguistics,mmsu}. For each sample $(a_i, q_i, O_i, y_i, R_i) \in \mathcal{D}_{\mathrm{src}}$, we apply an aspect selection function $\phi$ implemented with Qwen3-30B-A3B-Instruct-2507~\citep{qwen3}:
\begin{equation}
\phi(q_i, O_i, R_i, y_i) = \mathcal{A}_i \subseteq \mathcal{A},
\end{equation}
where $\mathcal{A}_i$ denotes the minimal subset of perception aspects that the Perceiver needs to consider in order to answer the query $q_i$. Detailed definitions of the six perception aspects and the prompts used for the aspect selection function are provided in Appendix~\ref{app:aspect-definition} and Appendix~\ref{app:aspect-selection-prompt}, respectively.

\subsubsection{Reasoning-Aware Description Generation} 

In PERE, reasoning is delegated entirely to the Reasoner, as modern LLMs generally exhibit substantially stronger reasoning capabilities than SLMs~\citep{deepseekr1,gap1,gap2}. Consequently, the role of the Perceiver is to faithfully perceive the speech signal along query-oriented aspects and provide the Reasoner with the description necessary for downstream reasoning. However, the original CoTs in AudioMCQ contain both perceptual observations and reasoning steps leading to the final answer, making them unsuitable for directly supervising the Perceiver. We therefore define a description extraction function $\psi$, also implemented with Qwen3-30B-A3B-Instruct-2507~\citep{qwen3}, which rewrites the perceptual content in $R_i$ into a concise, reasoning-aware description $d_i$ while removing explicit reasoning traces and answer derivations:
\begin{equation}
\psi(q_i, O_i, R_i, y_i, \mathcal{A}_i) = d_i.
\end{equation}
To ensure that each description contains sufficient evidence for downstream reasoning, we apply a reasoning-sufficiency filter $\mathcal{M}_{\mathrm{filter}}$ implemented with Qwen2-7B-Instruct~\citep{qwen2}. Let $\hat{y}_i = \mathcal{M}_{\mathrm{filter}}(q_i, O_i, d_i)$ denote the answer inferred by $\mathcal{M}_{\mathrm{filter}}$ from the query, candidate choices, and generated description alone. The filter retains a sample if and only if the inferred answer matches the ground-truth answer, \textit{i.e.}, $\mathbb{I}\!\left[\hat{y}_i = y_i\right] = 1$. The resulting training corpus $\mathcal{D}_{\mathrm{PERE}}$ is defined as
\begin{equation}
\mathcal{D}_{\mathrm{PERE}} = \left\{(a_i, q_i, O_i, y_i, \mathcal{A}_i, d_i) : \hat{y}_i = y_i\right\},
\end{equation}
where $|\mathcal{D}_{\mathrm{PERE}}| = M \leq N$ denotes the number of samples after filtering. Following~\cite{AudioMCQ}, we further partition $\mathcal{D}_{\mathrm{PERE}}$ into a weak audio-contribution subset, $\mathcal{D}_{\mathrm{PERE}}^{\mathrm{weak}}$, and a strong audio-contribution subset, $\mathcal{D}_{\mathrm{PERE}}^{\mathrm{strong}}$. The former subset is used for SFT stage, while the latter subset is used for RL stage. The prompts used for description extraction function and filtering are provided in Appendix~\ref{app:description-extraction-prompt} and Appendix~\ref{app:reasoner-filter-prompt}, respectively. 

\subsection{Supervised Fine-tuning}
\label{sec:sft}

The Perceiver in PERE is initialized from a direct-response SLM. The objective of supervised fine-tuning is to transform this backbone into a dedicated perception module that first identifies the perception aspects relevant to the query and then faithfully generates a structured description, rather than directly producing an answer. However, naively eliminating the answer-generation behavior may inadvertently degrade the model's speech perception capabilities (see Section~\ref{sec:ablation}). To mitigate this issue, we duplicate $\mathcal{D}_{\mathrm{PERE}}^{\mathrm{weak}}$ and optimize the Perceiver using two SFT objectives. The same speech-query-choice tuple $(a_i, q_i, O_i)$ is wrapped with different task prompts: $p_{\mathrm{perc}}$ for perception-only SFT and $p_{\mathrm{ans}}$ for answer-preserving SFT. The $p_{\mathrm{perc}}$ and $p_{\mathrm{ans}}$ prompts are provided in Appendix~\ref{app:perceiver-prompt} and Appendix~\ref{app:answer-preserving-sft-prompt}, respectively.

\textbf{Perception-only SFT.} Under prompt $p_{\mathrm{perc}}$, for each sample $(a_i, q_i, O_i, y_i, \mathcal{A}_i, d_i) \in \mathcal{D}_{\mathrm{PERE}}^{\mathrm{weak}}$, the Perceiver is trained to generate a structured target response $t_i$ that explicitly encodes the ground-truth aspect set $\mathcal{A}_i$ and the corresponding description $d_i$ in a predefined format:
\begin{equation}
t_i = \texttt{<aspects>}\,\mathcal{A}_i\,\texttt{</aspects><description>}\,d_i\,\texttt{</description>}.
\label{eq:sft-perc-target}
\end{equation}

\textbf{Answer-preserving SFT.} Under prompt $p_{\mathrm{ans}}$, for the duplicated copies, the Perceiver is instructed to produce the final answer from the same speech, query, and candidate choices. Let $c_{i,y_i}$ denote the ground-truth answer text corresponding to answer index $y_i$. The model is supervised to generate a structured target response $u_i$ in the form:
\begin{equation}
u_i = \texttt{<answer>}\,c_{i,y_i}\,\texttt{</answer>}.
\end{equation}

Let $\pi_\theta$ denote the Perceiver policy parameterized by $\theta$. The two SFT objectives are optimized with standard token-level cross-entropy losses:
\begin{equation}
\mathcal{L}_{\mathrm{SFT}}^{\mathrm{perc}}(\theta) = - \mathbb{E}_{(a_i, q_i, O_i, \mathcal{A}_i, d_i) \sim \mathcal{D}_{\mathrm{PERE}}^{\mathrm{weak}}} \left[ \log \pi_\theta(t_i \mid a_i, q_i, O_i, p_{\mathrm{perc}}) \right],
\end{equation}
\begin{equation}
\mathcal{L}_{\mathrm{SFT}}^{\mathrm{ans}}(\theta) = - \mathbb{E}_{(a_i, q_i, O_i, y_i) \sim \mathcal{D}_{\mathrm{PERE}}^{\mathrm{weak}}} \left[ \log \pi_\theta(u_i \mid a_i, q_i, O_i, p_{\mathrm{ans}}) \right],
\end{equation}
and the overall SFT objective is defined as
\begin{equation}
\mathcal{L}_{\mathrm{SFT}}(\theta) = \mathcal{L}_{\mathrm{SFT}}^{\mathrm{perc}}(\theta) + \mathcal{L}_{\mathrm{SFT}}^{\mathrm{ans}}(\theta).
\end{equation}
This dual-objective SFT procedure equips the Perceiver with the basic perception behavior and output format. In the subsequent RL training, we start from the SFT checkpoint and further optimize the Perceiver to perform query-oriented and reasoning-aware perception.

\subsection{Query-oriented and Reasoning-aware Perception Optimization}

Inspired by Group Relative Policy Optimization (GRPO)~\citep{grpo}, originally developed for enhancing LLM performance on mathematical reasoning tasks, we propose Query-Oriented and Reasoning-Aware Perception Optimization (QRPO) for training Perceivers in speech understanding. QRPO encourages the Perceiver to dynamically select appropriate perception aspects conditioned on the current query. Moreover, it explicitly bridges perception and reasoning by using the Reasoner's output as a reward signal to optimize the perception and description quality. Consequently, the perception process of the Perceiver and the reasoning process of the Reasoner are well-aligned. 

\begin{figure}[t]
    \centering
    \includegraphics[width=\linewidth]{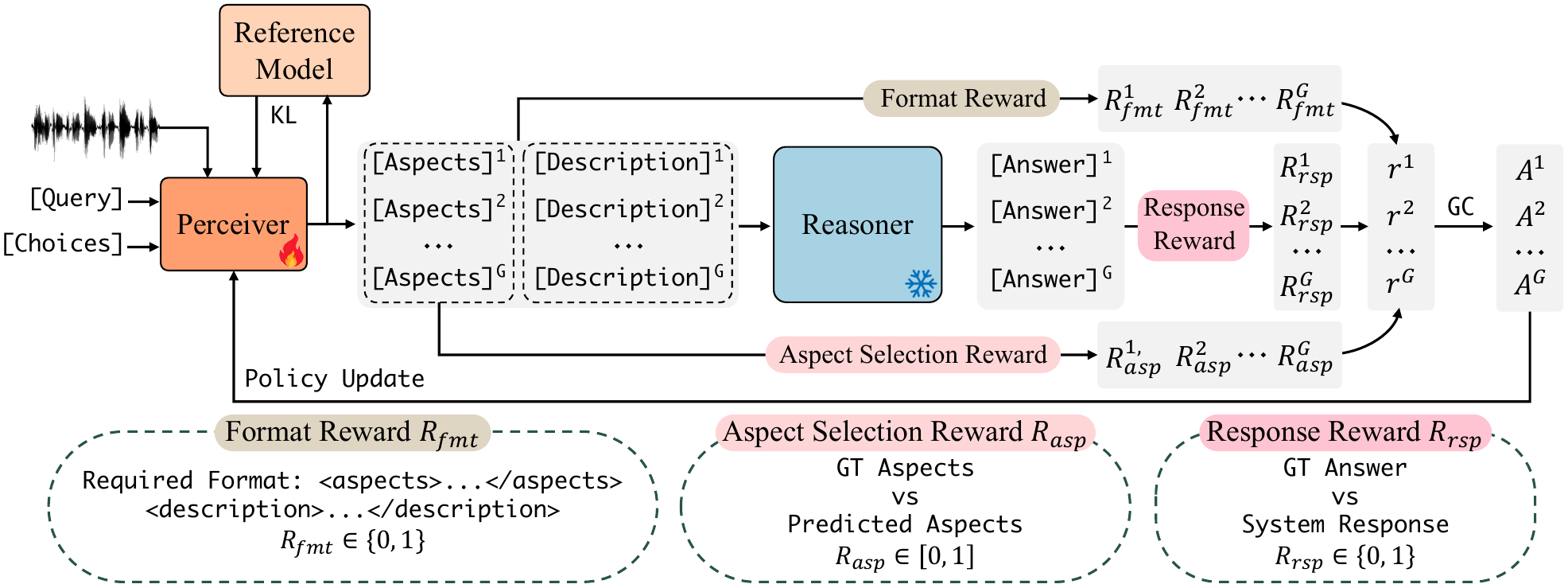}
    \caption{Overview of the QRPO procedure. GC and KL are the abbreviations of group computation and Kullback-Leibler divergence, respectively. The sample index subscript $i$ is omitted for brevity.}
    \label{fig:qrpo}
\end{figure}

The overview of QRPO is illustrated in Figure~\ref{fig:qrpo}. For a training sample $(a_i, q_i, O_i, y_i, \mathcal{A}_i, d_i) \in \mathcal{D}_{\mathrm{PERE}}^{\mathrm{strong}}$, the Perceiver policy $\pi_\theta$ samples a group of $G$ serialized outputs $\{o_i^g\}_{g=1}^{G}$, where each $o_i^g$ is parsed into a predicted aspect set $\hat{\mathcal{A}}_i^g$ and a generated description $\hat{d}_i^g$. Let $\mathcal{M}_{\mathrm{reasoner}}$ denote the frozen Reasoner in QRPO. For each rollout, the Reasoner produces a predicted answer index $\hat{y}_i^g = \mathcal{M}_{\mathrm{reasoner}}(q_i, O_i, \hat{d}_i^g, p_{\mathrm{reasoner}})$, where $p_{\mathrm{reasoner}}$ is the reasoning prompt provided in Appendix~\ref{app:reasoner-filter-prompt}. Subsequently, QRPO assigns each rollout a composite reward from three components: format reward $R_{\mathrm{fmt}}$, aspect selection reward $R_{\mathrm{asp}}$, and response reward $R_{\mathrm{rsp}}$.

\subsubsection{Reward Design}

\textbf{Format reward.} The Perceiver is required to produce outputs in the same structured format as the SFT target defined in Equation~\ref{eq:sft-perc-target}. The format reward is defined as
\begin{equation}
R_{\mathrm{fmt},i}^{g} =
\begin{cases}
1, & \text{if } o_i^g \text{ can be parsed into } \hat{\mathcal{A}}_i^g \text{ and } \hat{d}_i^g \text{ under the above format}, \\
0, & \text{otherwise}.
\end{cases}
\end{equation}
Although the SFT stage already teaches the Perceiver to generate formatted outputs, we empirically find that incorporating a format reward during RL further improves training stability.

\textbf{Aspect selection reward.} To encourage query-oriented aspect selection, we measure the agreement between the predicted aspect set $\hat{\mathcal{A}}_i^g$ and the ground-truth aspect set $\mathcal{A}_i$ using the F1 score:
\begin{equation}
R_{\mathrm{asp},i}^{g} = \mathrm{F1}(\hat{\mathcal{A}}_i^g, \mathcal{A}_i) = \frac{2 \left|\hat{\mathcal{A}}_i^g \cap \mathcal{A}_i\right|}{\left|\hat{\mathcal{A}}_i^g\right| + \left|\mathcal{A}_i\right|}.
\end{equation}

\textbf{Response reward.} To align perception with downstream reasoning, the response reward is defined based on whether the Reasoner recovers the correct answer:
\begin{equation}
R_{\mathrm{rsp},i}^{g} = \mathbb{I}\!\left[\hat{y}_i^g = y_i\right].
\end{equation}
This reward directly encourages the Perceiver to describe speech in a way that better supports downstream reasoning. The final reward for rollout $g$ is a weighted combination of the three components:
\begin{equation}
r_i^g = \lambda_{\mathrm{fmt}} R_{\mathrm{fmt},i}^{g} + \lambda_{\mathrm{asp}} R_{\mathrm{asp},i}^{g} + \lambda_{\mathrm{rsp}} R_{\mathrm{rsp},i}^{g},
\end{equation}
where $\lambda_{\mathrm{fmt}}$, $\lambda_{\mathrm{asp}}$, and $\lambda_{\mathrm{rsp}}$ are hyperparameters that balance the three rewards.

\subsubsection{Objective of QRPO}

Following GRPO~\citep{grpo}, QRPO estimates the advantage of each rollout using group-relative normalization within the sampled outputs for the same input. For sample $i$, let $\mu_i$ and $\sigma_i$ denote the mean and standard deviation of $\{r_i^g\}_{g=1}^{G}$. The advantage of rollout $g$ is computed as
\begin{equation}
A_i^g = \frac{r_i^g - \mu_i}{\sigma_i + \delta},
\end{equation}
where $\delta$ is a small constant for numerical stability. QRPO then optimizes the Perceiver by maximizing the following objective:
\begin{equation}
\begin{split}
\mathcal{J}_{\mathrm{QRPO}}(\theta) ={}& \mathbb{E}_{x_i \sim \mathcal{D}_{\mathrm{PERE}}^{\mathrm{strong}},\, \{o_i^g\}_{g=1}^{G} \sim \pi_{\theta_{\mathrm{old}}}(\cdot \mid x_i)} \Bigg[ \frac{1}{G} \sum_{g=1}^{G} \frac{1}{|o_i^g|} \sum_{\tau=1}^{|o_i^g|} \\
& \min \big( \rho_{i,\tau}^g A_i^g,\; \mathrm{clip}(\rho_{i,\tau}^g, 1-\epsilon, 1+\epsilon)\, A_i^g \big) - \beta\, \mathbb{D}_{\mathrm{KL}}\!\left[\pi_\theta \,\|\, \pi_{\mathrm{ref}}\right] \Bigg],
\end{split}
\end{equation}
where $x_i = (a_i, q_i, O_i)$ is the Perceiver input, $|o_i^g|$ is the token length of the serialized rollout $g$, $\rho_{i,\tau}^g = \pi_\theta(o_{i,\tau}^g \mid x_i, o_{i,<\tau}^g) / \pi_{\theta_{\mathrm{old}}}(o_{i,\tau}^g \mid x_i, o_{i,<\tau}^g)$ is the importance sampling ratio at token position $\tau$, $\epsilon$ is the clipping threshold, $\beta$ is the KL penalty coefficient, and $\pi_{\mathrm{ref}}$ is the reference policy initialized from the SFT checkpoint. 

\section{Experimental Setup}

\subsection{Implementation Details}
\label{sec:implementation}

\textbf{Models.} The Perceiver is initialized from Qwen2.5-Omni-7B~\citep{qwen25omni}. Qwen2-7B-Instruct~\citep{qwen2} is used as the Reasoner during RL training and is subsequently replaced by Qwen3-30B-A3B-Instruct-2507~\citep{qwen3} for evaluation. Results of using different models as the Perceiver or the Reasoner are reported in Appendix~\ref{app:different-perceiver} and Appendix~\ref{app:different-reasoner}, respectively. 

\textbf{Optimization.} For the SFT stage, the Perceiver is trained for 5 epochs with a per-device batch size of 16. For the RL stage, the Perceiver is trained for 1 epoch with a per-device batch size of 6 and gradient accumulation over 4 steps. In both stages, optimization is performed using AdamW~\citep{adamw} with a learning rate of $1\times10^{-6}$, a cosine annealing schedule~\citep{sgdr}, and a warmup ratio of 0.05. The Perceiver is trained in bfloat16 precision using DeepSpeed ZeRO-2 across 16 NVIDIA H100 GPUs. The Reasoner remains frozen throughout the process.

\textbf{QRPO hyperparameters.} During the RL stage, the Perceiver generates $G=8$ rollouts for each input, with a maximum generation length of 512 tokens. Rollouts are sampled using a temperature of 1.2, top-$p$ of 0.92, top-$k$ of 20, and a repetition penalty of 1.05. The Reasoner is decoded using each checkpoint’s official generation configuration.
The reward weights are empirically set to $\lambda_{\mathrm{fmt}}=0.1$, $\lambda_{\mathrm{asp}}=0.2$, and $\lambda_{\mathrm{rsp}}=0.7$, while the KL regularization coefficient is fixed at $\beta=0.05$.

\subsection{Training Corpora}
\label{sec:training_corpora}

All training data are drawn from the SpeechCraft subset of AudioMCQ~\citep{AudioMCQ,speechcraft}. After the curation pipeline in Section~\ref{sec:data-curation}, we obtain two partitioned corpora: $\mathcal{D}_{\mathrm{PERE}}^{\mathrm{weak}}$ for SFT training and $\mathcal{D}_{\mathrm{PERE}}^{\mathrm{strong}}$ for RL training, following the weak-to-strong training strategy in~\citet{AudioMCQ}. Specifically, $\mathcal{D}_{\mathrm{PERE}}^{\mathrm{weak}}$ contains 74,475 samples, from which we randomly hold out 500 samples for validation. Since each sample is duplicated for the dual-objective SFT procedure in Section~\ref{sec:sft}, the effective number of training and validation instances during the SFT training is doubled to 147,950 and 1,000, respectively. $\mathcal{D}_{\mathrm{PERE}}^{\mathrm{strong}}$ contains 124,051 samples, from which we randomly hold out 1,000 samples for validation during the RL training. During both the SFT and RL stages, we always provide candidate options to PERE. At evaluation time, whether candidate options are provided depends on their availability and on the evaluation setting.

\subsection{Evaluation Benchmarks}

\textbf{Conventional MCQ setting.} We evaluate PERE on three commonly used multiple-choice question answering benchmarks: MMAU~\citep{mmau}, MMSU~\citep{mmsu}, and MMAR~\citep{mmar}. Since our focus is on speech understanding, we evaluate only the speech subsets of MMAU and MMAR. In contrast, MMSU is specifically designed for spoken language understanding and is therefore evaluated in its entirety. Under this setting, candidate answer options are provided to the system, which is instructed to select the correct answer from the given choices. We report accuracy as the evaluation metric.

% \textbf{Open-ended setting.} In practical applications, users typically provide only a speech signal and a query, without candidate answer options. To evaluate performance under a more realistic scenario, we conduct additional experiments on MMAU, MMSU, and MMAR, where candidate options are provided exclusively to the Reasoner and withheld from the Perceiver. This setting enables us to assess the Perceiver's behavior under realistic conditions, while still allowing the Reasoner to select from the available options, thereby facilitating straightforward accuracy computation. For a fair comparison with existing models, baseline SLMs are also restricted to speech and query inputs only; their outputs are subsequently passed to the same Reasoner used in PERE, together with the candidate options, to produce the final answer. Furthermore, we evaluate PERE on the \texttt{speech\_QA} split of the chat subset in AIR-Bench~\citep{airbench}, a natively open-ended benchmark that does not provide candidate answer options. Instead of measuring accuracy, model outputs are evaluated by an LLM judge implemented with Qwen3-30B-A3B-Instruct-2507~\citep{qwen3}, which assigns a score on a scale of 1 to 10. The judging prompt is provided in Appendix~\ref{app:judging-prompt}.

\color{b}
\textbf{Perceiver-blind and open-ended settings.} In practical applications, users typically provide only a speech signal and a query, without candidate options. To evaluate performance under more realistic conditions, we consider two complementary settings. In the perceiver-blind setting, candidate options are withheld from the Perceiver and provided exclusively to the Reasoner. This design allows us to evaluate the Perceiver's option-unaware perception capability while retaining accuracy as an objective and intuitive evaluation metric. For a fair comparison, baseline SLMs are also restricted to speech and query inputs only under this setting. In the open-ended setting, candidate options are withheld from the entire system, and the outputs are evaluated by an LLM judge implemented with Qwen3-30B-A3B-Instruct-2507~\citep{qwen3}, which assigns a score on a scale of 1 to 10. We further evaluate PERE on the \texttt{speech\_QA} split of the chat subset in AIR-Bench~\citep{airbench}, a natively open-ended benchmark that does not provide candidate options. The judging prompt is provided in Appendix~\ref{app:judging-prompt}. In both settings, the outputs of all baselines are passed to the same Reasoner used in PERE to generate the final responses.
\color{black}

\section{Experimental Results}

In this section, we first compare PERE with existing SLMs and then conduct ablation studies on the key components of PERE. Additional experiments and analyses are provided in the Appendix.

\subsection{Speech Understanding Performance}

\begin{table}[t]
% \caption{Speech understanding performance under the conventional MCQ and open-ended settings. Results for prior work under the conventional MCQ setting are taken from the original papers or the corresponding benchmark leaderboards. Results under the open-ended setting are obtained by evaluating the official checkpoints released by these models under our evaluation protocol.}
\caption{Speech understanding performance under the conventional MCQ, perceiver-blind, and open-ended settings. Results for prior work under the conventional MCQ setting are taken from the original papers or the benchmark leaderboards. Results under the perceiver-blind and open-ended settings are obtained by evaluating the official checkpoints under our evaluation protocol.}
\label{tab:main-results}
\label{tab:mcq-results}
\label{tab:open-ended-results}
\begin{center}
\footnotesize
\resizebox{\linewidth}{!}{%
\begin{tabular}{@{}lccccccc@{}}
\toprule
\multirow{2}{*}{Model} & \multicolumn{2}{c}{MMAU} & \multicolumn{3}{c}{MMSU} & \multirow{2}{*}{MMAR} & \multirow{2}{*}{\makecell{AIR\\Bench}} \\
\cmidrule(lr){2-3} \cmidrule(lr){4-6}
& Test-mini & Test & Per. & Rea. & Avg & & \\
\midrule
\multicolumn{8}{c}{\textbf{Conventional MCQ Setting}} \\
\midrule
Audio-CoT~\citep{audio-cot}             & 55.26 & --    & --             & --    & --    & 34.01 & -- \\
% Audio-Thinker~\citep{audiothinker}    & 76.88 & 75.16 & --             & --    & --    & 64.29 & -- \\
Audio-Reasoner~\citep{audioreasoner}    & 66.07 & 62.53 & --             & --    & --    & 32.99 & -- \\
Audio Flamingo 3~\citep{audioflamingo}  & 66.37 & 66.97 & --             & --    & 62.30 & --    & -- \\
Baichuan-Omni~\citep{baichuan}          & --    & --    & 35.42          & 67.19 & 50.58 & 40.48 & -- \\
% Covo-Audio~\citep{covo}               & 71.17 & 71.56 & 58.95          & 74.83 & 66.64 & 62.50 & -- \\
DIFFA~\citep{diffa}                     & 59.46 & --    & 40.28          & 72.92 & 56.04 & --    & -- \\
EvA~\citep{eva}                         & 68.47 & --    & 47.52          & 75.41 & 62.24 & 63.01 & -- \\
GAMA~\citep{gama}                       & 12.91 & 16.97 & --             & --    & --    & 27.89 & -- \\
Kimi-Audio~\citep{kimi}                 & 62.16 & 56.57 & 43.52          & 76.03 & 59.28 & --    & -- \\
% MiMo-Audio~\citep{mimoaudio}          & 68.17 & 70.77 & \textbf{51.71} & 74.79 & 62.88 & --    & -- \\
Mellow~\citep{Mellow}                   & 29.73 & 38.77 & --             & --    & --    & 24.83 & -- \\
Qwen2-Audio-Instruct~\citep{qwen2audio} & 55.26 & 55.37 & 39.02          & 68.90 & 53.27 & 32.31 & -- \\
Qwen2.5-Omni-3B~\citep{qwen25omni}      & --    & --    & 42.37          & 72.76 & 56.83 & 53.74 & -- \\
Qwen2.5-Omni-7B~\citep{qwen25omni}      & 70.57 & 68.90 & 42.50          & 79.83 & 60.57 & 59.86 & -- \\
SALMONN~\citep{salmonn}                 & 26.43 & 28.77 & --             & --    & --    & 34.69 & -- \\
\midrule
\textbf{PERE (Ours)} & \textbf{74.47} & \textbf{69.73} & \textbf{48.01} & \textbf{80.36} & \textbf{63.16} & \textbf{64.93} & -- \\
\bottomrule
\toprule
\multicolumn{8}{c}{\textcolor{b}{\textbf{Perceiver-Blind Setting}}} \\
\midrule
Audio-Reasoner~\citep{audioreasoner}    & 60.47 & 58.23 & 42.07 & 77.56 & 59.41 & 56.80 & -- \\
Audio Flamingo 3~\citep{audioflamingo}  & 52.85 & 50.37 & 44.57 & 78.02 & 60.86 & 55.44 & -- \\
Baichuan-Omni~\citep{baichuan}          & 54.65 & 48.93 & 43.02 & 71.82 & 57.10 & 47.96 & -- \\
DIFFA~\citep{diffa}                     & 44.14 & 40.00 & 40.48 & 58.16 & 49.04 & 31.97 & -- \\
GAMA~\citep{gama}                       & 27.03 & 25.57 & 31.04 & 47.27 & 39.58 & 22.11 & -- \\
Kimi-Audio~\citep{kimi}                 & 56.46 & 51.87 & 44.52 & 74.47 & 59.08 & 46.26 & -- \\
Mellow~\citep{Mellow}                   & 40.84 & 38.00 & 32.73 & 48.12 & 39.95 & 33.67 & -- \\
Qwen2-Audio-Instruct~\citep{qwen2audio} & 54.65 & 47.20 & 43.82 & 72.58 & 57.75 & 38.44 & -- \\
Qwen2.5-Omni-3B~\citep{qwen25omni}      & 55.56 & 51.23 & 45.51 & 73.95 & 59.28 & 44.90 & -- \\
Qwen2.5-Omni-7B~\citep{qwen25omni}      & 58.86 & 49.77 & 46.76 & 75.13 & 60.50 & 47.96 & -- \\
SALMONN~\citep{salmonn}                 & 30.75 & 29.87 & 28.31 & 52.42 & 40.05 & 39.46 & -- \\
\midrule
\textbf{PERE (Ours)} & \textbf{65.47} & \textbf{60.97} & \textbf{48.57} & \textbf{80.60} & \textbf{64.14} & \textbf{57.14} & -- \\
\bottomrule
\toprule
\multicolumn{8}{c}{\textcolor{b}{\textbf{Open-Ended Setting}}} \\
\midrule
\textcolor{b}{Audio-Reasoner~\citep{audioreasoner}}    & \textcolor{b}{5.41} & \textcolor{b}{--} & \textcolor{b}{4.62} & \textcolor{b}{6.79} & \textcolor{b}{5.67} & \textcolor{b}{5.23} & 6.54 \\
\textcolor{b}{Audio Flamingo 3~\citep{audioflamingo}}  & \textcolor{b}{5.11} & \textcolor{b}{--} & \textcolor{b}{4.77} & \textcolor{b}{6.56} & \textcolor{b}{5.64} & \textcolor{b}{5.10} & 7.35 \\
\textcolor{b}{Baichuan-Omni~\citep{baichuan}}          & \textcolor{b}{5.06} & \textcolor{b}{--} & \textcolor{b}{4.32} & \textcolor{b}{6.08} & \textcolor{b}{5.18} & \textcolor{b}{4.98} & 7.27 \\
\textcolor{b}{DIFFA~\citep{diffa}}                     & \textcolor{b}{4.28} & \textcolor{b}{--} & \textcolor{b}{3.43} & \textcolor{b}{3.27} & \textcolor{b}{3.35} & \textcolor{b}{3.62} & 5.94 \\
\textcolor{b}{GAMA~\citep{gama}}                       & \textcolor{b}{2.27} & \textcolor{b}{--} & \textcolor{b}{2.11} & \textcolor{b}{2.44} & \textcolor{b}{2.27} & \textcolor{b}{2.77} & 4.22 \\
\textcolor{b}{Kimi-Audio~\citep{kimi}}                 & \textcolor{b}{5.07} & \textcolor{b}{--} & \textcolor{b}{4.30} & \textcolor{b}{5.99} & \textcolor{b}{5.12} & \textcolor{b}{4.82} & 6.81 \\
\textcolor{b}{Mellow~\citep{Mellow}}                   & \textcolor{b}{2.48} & \textcolor{b}{--} & \textcolor{b}{3.00} & \textcolor{b}{2.29} & \textcolor{b}{2.66} & \textcolor{b}{3.02} & 2.51 \\
\textcolor{b}{Qwen2-Audio-Instruct~\citep{qwen2audio}} & \textcolor{b}{4.48} & \textcolor{b}{--} & \textcolor{b}{4.50} & \textcolor{b}{5.97} & \textcolor{b}{5.21} & \textcolor{b}{4.30} & 7.61 \\
\textcolor{b}{Qwen2.5-Omni-3B~\citep{qwen25omni}}      & \textcolor{b}{4.94} & \textcolor{b}{--} & \textcolor{b}{4.28} & \textcolor{b}{6.35} & \textcolor{b}{5.28} & \textcolor{b}{4.86} & 7.27 \\
\textcolor{b}{Qwen2.5-Omni-7B~\citep{qwen25omni}}      & \textcolor{b}{5.68} & \textcolor{b}{--} & \textcolor{b}{4.75} & \textcolor{b}{6.45} & \textcolor{b}{5.57} & \textcolor{b}{5.09} & 7.79 \\
\textcolor{b}{SALMONN~\citep{salmonn}}                 & \textcolor{b}{1.56} & \textcolor{b}{--} & \textcolor{b}{1.32} & \textcolor{b}{2.10} & \textcolor{b}{1.70} & \textcolor{b}{2.43} & 3.00 \\
\midrule
\textcolor{b}{\textbf{PERE (Ours)}} & \textcolor{b}{\textbf{6.20}} & \textcolor{b}{--} & \textcolor{b}{\textbf{5.00}} & \textcolor{b}{\textbf{6.98}} & \textcolor{b}{\textbf{5.96}} & \textcolor{b}{\textbf{5.62}} & \textbf{8.32} \\
\bottomrule
\end{tabular}%
}
\end{center}
\end{table}

\textbf{Conventional MCQ setting.}
As shown in the upper half of Table~\ref{tab:main-results}, PERE consistently outperforms existing SLMs across all benchmarks under the MCQ setting. Specifically, PERE achieves 74.47\% on MMAU Test-mini and 69.73\% on MMAU Test. On MMSU, PERE attains an average accuracy of 63.16\%, with improvements observed on both the Perception and Reasoning subsets. On MMAR, PERE achieves 64.93\%, surpassing all previous systems by a substantial margin. 
\textcolor{b}{To further ensure a fair comparison, we also re-evaluate the MCQ baselines under a unified protocol with the same Reasoner, prompts, and scoring as PERE in Appendix~\ref{app:unified-mcq}.}

\color{b}
\textbf{Perceiver-blind and open-ended settings.}
The middle and lower parts of Table~\ref{tab:main-results} report the results under the perceiver-blind and open-ended settings, respectively, 
\color{black}
where the performance gap between PERE and existing methods becomes even more pronounced.
\textcolor{b}{Under the perceiver-blind setting,} PERE achieves 65.47\% on MMAU Test-mini and 60.97\% on MMAU Test. On MMSU, PERE attains the highest average accuracy of 64.14\%, while remaining highly competitive on MMAR with a score of 57.14\%. 
\textcolor{b}{Under the open-ended setting, PERE achieves scores of 6.20, 5.96, 5.62, and 8.32 on MMAU Test-mini, MMSU, MMAR, and AIR-Bench, respectively, outperforming all existing systems.}
These results demonstrate that PERE generalizes effectively to realistic deployment scenarios where candidate answer options are unavailable.

\subsection{Ablation Studies}
\label{sec:ablation}

\begin{table}[t]
\caption{Ablation study of perception paradigms, SFT objectives, training stages, and QRPO reward components. Results on MMAU, MMSU, and MMAR are reported under the MCQ setting.}
\label{tab:ablation}
\begin{center}
\footnotesize
\begin{tabular}{@{}lccccccc@{}}
\toprule
\multirow{2}{*}{Variant} & \multicolumn{2}{c}{MMAU} & \multicolumn{3}{c}{MMSU} & \multirow{2}{*}{MMAR} & \multirow{2}{*}{\makecell{AIR\\Bench}} \\
\cmidrule(lr){2-3} \cmidrule(lr){4-6}
& Test-mini & Test & Per. & Rea. & Avg & & \\
\midrule
\multicolumn{8}{c}{\textbf{Implicit Perception}} \\
Qwen2.5-Omni-7B               & 70.57 & 68.90 & 42.50 & 79.83 & 60.57 & 59.86 & 7.79 \\
Qwen2.5-Omni-7B (Fine-tuned)  & 72.07 & 68.67 & 44.64 & 79.96 & 61.28 & 59.86 & 7.10 \\
\midrule
\multicolumn{8}{c}{\textbf{Query-Agnostic Perception}} \\
Generic Captions + Reasoner   & 71.77 & 65.67 & 45.78 & 76.16 & 60.49 & 59.18 & 7.67 \\
\midrule
\multicolumn{8}{c}{\textbf{Query-Oriented and Reasoning-Aware Perception}} \\
Qwen2.5-Omni-7B + Reasoner                   & 65.77 & 65.87          & 45.59 & 74.36 & 59.59 & 50.34 & 8.06 \\
\quad \textcolor{b}{+ QRPO }                        & \textcolor{b}{66.97} & \textcolor{b}{67.27} & \textcolor{b}{43.27} & \textcolor{b}{75.41} & \textcolor{b}{58.83} & \textcolor{b}{61.90} & \textcolor{b}{8.05} \\
\quad \textcolor{b}{+ Dual-objective SFT w/o asp}   & \textcolor{b}{71.47} & \textcolor{b}{69.10} & \textcolor{b}{46.49} & \textcolor{b}{79.09} & \textcolor{b}{62.28} & \textcolor{b}{57.82} & \textcolor{b}{8.21} \\
\qquad \textcolor{b}{+ QRPO w/o $R_{\mathrm{asp}}$} & \textcolor{b}{72.67} & \textcolor{b}{69.67} & \textcolor{b}{46.36} & \textcolor{b}{79.30} & \textcolor{b}{62.30} & \textcolor{b}{62.24} & \textcolor{b}{8.25} \\
\quad + Perception-only SFT                  & 70.27 & 68.33          & 45.85 & 78.88 & 61.84 & 57.82 & \textcolor{b}{8.22} \\
\qquad + Answer-preserving SFT               & 71.17 & 69.33          & 47.01 & 78.36 & 62.16 & 59.52 & \textcolor{b}{8.23} \\
\qquad \quad + QRPO w/o $R_{\mathrm{fmt}}$ & 69.67 & 69.43          & 47.44 & 78.55 & 62.51 & 62.52 & 8.17 \\
\qquad \quad + QRPO w/o $R_{\mathrm{asp}}$ & 72.07 & \textbf{70.20} & 46.34 & 79.55 & 62.41 & 61.16 & 8.22 \\
\qquad \quad + QRPO w/o $R_{\mathrm{rsp}}$ & 72.07 & 69.43          & 46.13 & 78.67 & 61.90 & 60.82 & 8.16 \\
\qquad \quad + QRPO (PERE) & \textbf{74.47} & 69.73 & \textbf{48.01} & \textbf{80.36} & \textbf{63.16} & \textbf{64.93} & \textbf{8.32} \\
\bottomrule
\end{tabular}
\end{center}
\end{table}

\textbf{Effectiveness of query-oriented and reasoning-aware perception.}
Table~\ref{tab:ablation} compares three perception paradigms. Under implicit perception, to control for the influence of training data, 
we fine-tune Qwen2.5-Omni-7B
\textcolor{b}{to directly generate answers using both $\mathcal{D}_{\mathrm{PERE}}^{\mathrm{weak}}$ and $\mathcal{D}_{\mathrm{PERE}}^{\mathrm{strong}}$, with the same number of training update steps as PERE. No RL is involved in this procedure.}
However, it yields only modest improvements over the original model. Under query-agnostic perception, generic captions generated by Qwen3-Captioner~\citep{qwen3-omni} are used as intermediate representations for the Reasoner. However, this approach does not consistently improve performance over the implicit baseline, suggesting that task-agnostic descriptions often fail to capture evidence critical for answering specific queries. In contrast, PERE employs a query-oriented and reasoning-aware perception paradigm, consistently achieving the strongest performance across all benchmarks.

\textbf{Effectiveness of SFT and RL training stages.}
We progressively build up the full PERE pipeline to assess the contribution of each training stage. As shown in the last part of Table~\ref{tab:ablation}, starting from the untrained Perceiver paired with the Reasoner, direct coupling yields relatively weak performance. Introducing perception-only SFT improves the results; however, performance still lags behind the implicit perception baseline on both MMAU and MMAR. Adding answer-preserving SFT further enhances performance, suggesting that retaining the Perceiver's answer-generation capability during SFT helps mitigate degradation in speech understanding ability. Finally, applying QRPO after SFT yields the largest gains, leading to consistent and substantial improvements across all benchmarks.
\color{b}
We further evaluate the importance of the dual-objective SFT stage by removing it and applying QRPO directly to the base model. The results show that RL-only training yields only limited improvements on MMAU and AIR-Bench and can even degrade performance on MMSU.
\color{black}

\textbf{Effectiveness of reward design.}
As shown in the last part of Table~\ref{tab:ablation}, removing the format reward $R_{\mathrm{fmt}}$ reduces training stability and leads to a noticeable performance drop on MMAU Test-mini. Removing the aspect selection reward $R_{\mathrm{asp}}$ or the response reward $R_{\mathrm{rsp}}$ degrades overall performance. The full QRPO objective with all three reward components achieves the best overall performance across all benchmarks, which demonstrates the effectiveness of our reward design.

\color{b}
\textbf{Effectiveness of explicit aspect selection.}
To evaluate the effectiveness of explicit aspect selection, we remove the aspect-related output from the perception-only SFT objective during the dual-objective SFT stage, requiring the model to generate only a speech description without explicitly identifying the aspect on which the description is based (denoted as w/o asp). Starting from the resulting checkpoint, we then perform QRPO training without the aspect selection reward. The results are summarized in the last part of Table~\ref{tab:ablation}. We observe that removing explicit aspect selection has little impact on performance after SFT. However, it leads to noticeable performance degradation following RL training, with scores dropping from 74.47 to 72.67 on MMAU Test-mini, from 63.16 to 62.30 on MMSU, and from 64.93 to 62.24 on MMAR. These results suggest that explicit aspect selection provides useful intermediate supervision that can be leveraged by the aspect selection reward during RL optimization, thereby enabling more targeted optimization of the model's query-conditioned speech perception.
\color{black}

\section{Conclusion}

We propose PERE, a modular Perceiver–Reasoner framework, together with QRPO, a reinforcement learning algorithm that enables query-oriented and reasoning-aware speech perception. Unlike implicit or query-agnostic perception, PERE explicitly determines what to perceive based on the query and expresses the perceived information in a form that facilitates downstream reasoning. Another key advantage of PERE is its plug-and-play Reasoner, which can be instantiated with arbitrary off-the-shelf LLMs, enabling direct access to state-of-the-art reasoning capabilities. Experiments on MMAU, MMSU, MMAR, and AIR-Bench demonstrate that PERE consistently outperforms existing speech language models under both conventional MCQ and more realistic open-ended settings.

\bibliography{iclr2027_conference}

@article{gpt4,
      title={GPT-4 Technical Report}, 
      author={OpenAI},
      year={2024},
      journal={arXiv preprint arXiv:2303.08774},
}

@article{gpt,
  title={Language models are few-shot learners},
  author={Brown, Tom and Mann, Benjamin and Ryder, Nick and Subbiah, Melanie and Kaplan, Jared D and Dhariwal, Prafulla and Neelakantan, Arvind and Shyam, Pranav and Sastry, Girish and Askell, Amanda and others},
  journal={Advances in neural information processing systems},
  volume={33},
  pages={1877--1901},
  year={2020}
}

@article{qwen3,
  title={Qwen3 technical report},
  author={Yang, An and Li, Anfeng and Yang, Baosong and Zhang, Beichen and Hui, Binyuan and Zheng, Bo and Yu, Bowen and Gao, Chang and Huang, Chengen and Lv, Chenxu and others},
  journal={arXiv preprint arXiv:2505.09388},
  year={2025}
}

@inproceedings{chen2026gogo,
title={Gogo: Group-wise granularity-ordered codec for stable and efficient speech generation},
author={Weidong Chen and Helen M. Meng and Xixin Wu},
booktitle={The Fourteenth International Conference on Learning Representations},
year={2026},
}

@inproceedings{tian2026ualm,
title={{UALM}: Unified Audio Language Model for Understanding, Generation and Reasoning},
author={Jinchuan Tian and Sang-gil Lee and Zhifeng Kong and Sreyan Ghosh and Arushi Goel and Chao-Han Huck Yang and Wenliang Dai and Zihan Liu and Hanrong Ye and Shinji Watanabe and Mohammad Shoeybi and Bryan Catanzaro and Rafael Valle and Wei Ping},
booktitle={The Fourteenth International Conference on Learning Representations},
year={2026},
}

@inproceedings{audioflamingo,
title={Audio Flamingo 3: Advancing Audio Intelligence with Fully Open Large Audio Language Models},
author={Sreyan Ghosh and Arushi Goel and Jaehyeon Kim and Sonal Kumar and Zhifeng Kong and Sang-gil Lee and Chao-Han Huck Yang and Ramani Duraiswami and Dinesh Manocha and Rafael Valle and Bryan Catanzaro},
booktitle={The Thirty-ninth Annual Conference on Neural Information Processing Systems},
year={2026}
}

@inproceedings{audioreasoner,
    title = "Audio-Reasoner: Improving Reasoning Capability in Large Audio Language Models",
    author = "Xie, Zhifei  and Lin, Mingbao  and Liu, Zihang  and Wu, Pengcheng  and Yan, Shuicheng  and Miao, Chunyan",
    booktitle = "Proceedings of the 2025 Conference on Empirical Methods in Natural Language Processing",
    year = "2025",
    pages = "23829--23851",
}

@article{dualspeechlm, 
title={DualSpeechLM: Towards Unified Speech Understanding and Generation via Dual Speech Token Modeling with Large Language Models}, 
volume={40}, 
number={40},
journal={Proceedings of the AAAI Conference on Artificial Intelligence}, 
author={Wang, Yuanyuan and Yang, Dongchao and Shao, Yiwen and Chen, Hangting and Zhao, Jiankun and Wu, Zhiyong and Meng, Helen and Wu, Xixin}, 
year={2026}, 
pages={33728--33736},
}

@article{stepaudio2,
  title={Step-audio 2 technical report},
  author={Wu, Boyong and Yan, Chao and Hu, Chen and Yi, Cheng and Feng, Chengli and Tian, Fei and Shen, Feiyu and Yu, Gang and Zhang, Haoyang and Li, Jingbei and others},
  journal={arXiv preprint arXiv:2507.16632},
  year={2025}
}

@article{qwen2audio,
  title={Qwen2-audio technical report},
  author={Chu, Yunfei and Xu, Jin and Yang, Qian and Wei, Haojie and Wei, Xipin and Guo, Zhifang and Leng, Yichong and Lv, Yuanjun and He, Jinzheng and Lin, Junyang and others},
  journal={arXiv preprint arXiv:2407.10759},
  year={2024}
}

@inproceedings{salmonn-omni,
title={{SALMONN}-omni: A Standalone Speech {LLM} without Codec Injection for Full-duplex Conversation},
author={Wenyi Yu and Siyin Wang and Xiaoyu Yang and Xianzhao Chen and Xiaohai Tian and Jun Zhang and Guangzhi Sun and Lu Lu and Yuxuan Wang and Chao Zhang},
booktitle={The Thirty-ninth Annual Conference on Neural Information Processing Systems},
year={2026},
}

@article{deepseekr1,
  title={Deepseek-r1: Incentivizing reasoning capability in llms via reinforcement learning},
  author={Guo, Daya and Yang, Dejian and Zhang, Haowei and Song, Junxiao and Wang, Peiyi and Zhu, Qihao and Xu, Runxin and Zhang, Ruoyu and Ma, Shirong and Bi, Xiao and others},
  journal={arXiv preprint arXiv:2501.12948},
  year={2025}
}

@article{grpo,
  title={Deepseekmath: Pushing the limits of mathematical reasoning in open language models},
  author={Shao, Zhihong and Wang, Peiyi and Zhu, Qihao and Xu, Runxin and Song, Junxiao and Bi, Xiao and Zhang, Haowei and Zhang, Mingchuan and Li, YK and Wu, Yang and others},
  journal={arXiv preprint arXiv:2402.03300},
  year={2024}
}

@INPROCEEDINGS{audio-cot,
  author={Ma, Ziyang and Chen, Zhuo and Wang, Yuping and Chng, Eng-Siong and Chen, Xie},
  booktitle={IEEE Automatic Speech Recognition and Understanding Workshop (ASRU)}, 
  title={Audio-CoT: Exploring Chain-of-Thought Reasoning in Large Audio Language Model}, 
  year={2025},
  volume={},
  number={},
  pages={1-6},
}

@article{cot,
  title={Chain-of-thought prompting elicits reasoning in large language models},
  author={Wei, Jason and Wang, Xuezhi and Schuurmans, Dale and Bosma, Maarten and Xia, Fei and Chi, Ed and Le, Quoc V and Zhou, Denny and others},
  journal={Advances in neural information processing systems},
  volume={35},
  pages={24824--24837},
  year={2022}
}

@inproceedings{mmau,
title={{MMAU}: A Massive Multi-Task Audio Understanding and Reasoning Benchmark},
author={S Sakshi and Utkarsh Tyagi and Sonal Kumar and Ashish Seth and Ramaneswaran Selvakumar and Oriol Nieto and Ramani Duraiswami and Sreyan Ghosh and Dinesh Manocha},
booktitle={The Thirteenth International Conference on Learning Representations},
year={2025},
}

@inproceedings{mmsu,
title={{MMSU}: A Massive Multi-task Spoken Language Understanding and Reasoning Benchmark},
author={Dingdong Wang and Junan Li and Jincenzi Wu and Dongchao Yang and Xueyuan Chen and Tianhua Zhang and Helen M. Meng},
booktitle={The Fourteenth International Conference on Learning Representations},
year={2026},
}

@article{mmar,
  title={{MMAR}: A challenging benchmark for deep reasoning in speech, audio, music, and their mix},
  author={Ma, Ziyang and Ma, Yinghao and Zhu, Yanqiao and Yang, Chen and Chao, Yi-Wen and Xu, Ruiyang and Chen, Wenxi and Chen, Yuanzhe and Chen, Zhuo and Cong, Jian and others},
  journal={Advances in Neural Information Processing Systems},
  volume={38},
  year={2026}
}

@inproceedings{airbench,
  title={{AIR-Bench}: Benchmarking large audio-language models via generative comprehension},
  author={Yang, Qian and Xu, Jin and Liu, Wenrui and Chu, Yunfei and Jiang, Ziyue and Zhou, Xiaohuan and Leng, Yichong and Lv, Yuanjun and Zhao, Zhou and Zhou, Chang and others},
  booktitle={Proceedings of the 62nd Annual Meeting of the Association for Computational Linguistics (Volume 1: Long Papers)},
  pages={1979--1998},
  year={2024}
}

@article{stepaudior1,
  title={Step-Audio-R1 Technical Report},
  author={Tian, Fei and Zhang, Xiangyu Tony and Zhang, Yuxin and Zhang, Haoyang and Li, Yuxin and Liu, Daijiao and Deng, Yayue and Wu, Donghang and Chen, Jun and Zhao, Liang and others},
  journal={arXiv preprint arXiv:2511.15848},
  year={2025}
}

@article{gap1,
  title={Closing the Modality Reasoning Gap for Speech Large Language Models},
  author={Wang, Chaoren and Lu, Heng and Zhang, Xueyao and Liu, Shujie and Lu, Yan and Li, Jinyu and Wu, Zhizheng},
  journal={arXiv preprint arXiv:2601.05543},
  year={2026}
}

@inproceedings{gap2,
  title={Understanding the Modality Gap: An Empirical Study on the Speech-Text Alignment Mechanism of Large Speech Language Models},
  author={Xiang, Bajian and Zhao, Shuaijiang and Guo, Tingwei and Zou, Wei},
  booktitle={Proceedings of the 2025 Conference on Empirical Methods in Natural Language Processing},
  pages={5187--5202},
  year={2025}
}

@inproceedings{ltu,
title={Listen, Think, and Understand},
author={Yuan Gong and Hongyin Luo and Alexander H. Liu and Leonid Karlinsky and James R. Glass},
booktitle={The Twelfth International Conference on Learning Representations},
year={2024},
}

@inproceedings{gama,
  title={{GAMA}: A large audio-language model with advanced audio understanding and complex reasoning abilities},
  author={Ghosh, Sreyan and Kumar, Sonal and Seth, Ashish and Evuru, Chandra Kiran Reddy and Tyagi, Utkarsh and Sakshi, S and Nieto, Oriol and Duraiswami, Ramani and Manocha, Dinesh},
  booktitle={Proceedings of the 2024 Conference on Empirical Methods in Natural Language Processing},
  pages={6288--6313},
  year={2024}
}

@article{bagpiper,
  title={Bagpiper: Solving open-ended audio tasks via rich captions},
  author={Tian, Jinchuan and Wang, Haoran and Su, Bo-Hao and Huang, Chien-yu and Wang, Qingzheng and Shi, Jiatong and Chen, William and Gong, Xun and Arora, Siddhant and Li, Chin-Jou and others},
  journal={arXiv preprint arXiv:2602.05220},
  year={2026}
}

@article{audiomind,
  title={Audio-Mind: An Auditable Agentic Framework for Audio Understanding},
  author={Wang, Yucheng and Peng, Jing and Li, Hanqi and Wang, Chenghao and Tu, Wenming and Xi, Yu and Sun, Zhaokai and Yu, Kai and Wang, Shuai},
  journal={arXiv preprint arXiv:2605.28480},
  year={2026}
}

@inproceedings{emotionthinker,
title={EmotionThinker: Prosody-Aware Reinforcement Learning for Explainable Speech Emotion Reasoning},
author={Dingdong Wang and Shujie Liu and Tianhua Zhang and Youjun Chen and Jinyu Li and Helen M. Meng},
booktitle={The Fourteenth International Conference on Learning Representations},
year={2026},
}

@inproceedings{audioentailment,
  title={Audio entailment: Assessing deductive reasoning for audio understanding},
  author={Deshmukh, Soham and Han, Shuo and Bukhari, Hazim and Elizalde, Benjamin and Gamper, Hannes and Singh, Rita and Raj, Bhiksha},
  booktitle={Proceedings of the AAAI Conference on Artificial Intelligence},
  volume={39},
  number={22},
  pages={23769--23777},
  year={2025}
}

@article{eva,
  title={EvA: An Evidence-First Audio Understanding Paradigm for LALMs},
  author={Xie, Xinyuan and Chen, Shunian and Liu, Zhiheng and Zhang, Yuhao and Lv, Zhiqiang and Liang, Liyin and Wang, Benyou},
  journal={arXiv preprint arXiv:2603.27667},
  year={2026}
}

@article{gou2025reasoning,
  title={Reasoning-Aligned Perception Decoupling for Scalable Multi-modal Reasoning},
  author={Gou, Yunhao and Chen, Kai and Liu, Zhili and Hong, Lanqing and Jin, Xin and Li, Zhenguo and Kwok, James T and Zhang, Yu},
  journal={arXiv preprint arXiv:2506.04559},
  year={2025}
}

@inproceedings{vstar,
  title={V*: Guided visual search as a core mechanism in multimodal LLMs},
  author={Wu, Penghao and Xie, Saining},
  booktitle={Proceedings of the IEEE/CVF Conference on Computer Vision and Pattern Recognition},
  pages={13084--13094},
  year={2024}
}

@article{viscot,
  title={Visual cot: Advancing multi-modal language models with a comprehensive dataset and benchmark for chain-of-thought reasoning},
  author={Shao, Hao and Qian, Shengju and Xiao, Han and Song, Guanglu and Zong, Zhuofan and Wang, Letian and Liu, Yu and Li, Hongsheng},
  journal={Advances in Neural Information Processing Systems},
  volume={37},
  pages={8612--8642},
  year={2024}
}

@article{deepeyes,
  title={Deepeyes: Incentivizing ``thinking with images'' via reinforcement learning},
  author={Zheng, Ziwei and Yang, Michael and Hong, Jack and Zhao, Chenxiao and Xu, Guohai and Yang, Le and Shen, Chao and Yu, Xing},
  journal={arXiv preprint arXiv:2505.14362},
  year={2025}
}

@article{gog,
  title={Glance-or-Gaze: Incentivizing LMMs to adaptively focus search via reinforcement learning},
  author={Bai, Hongbo and Zhou, Yujin and Wu, Yile and Chan, Chi-Min and Wen, Pengcheng and Pan, Kunhao and Han, Sirui and Guo, Yike},
  journal={arXiv preprint arXiv:2601.13942},
  year={2026}
}

@inproceedings{audiothinker,
  title={Audio-Thinker: Guiding Large Audio Language Model When and How to Think via Reinforcement Learning},
  author={Wu, Shu and Li, Chenxing and Wang, Wenfu and Zhang, Hao and Wang, Hualei and Yu, Meng and Yu, Dong},
  booktitle={Proceedings of the AAAI Conference on Artificial Intelligence},
  volume={40},
  number={40},
  pages={33962--33970},
  year={2026}
}

@article{audideepthinker,
  title={Audio-DeepThinker: Progressive Reasoning-Aware Reinforcement Learning for High-Quality Chain-of-Thought Emergence in Audio Language Models},
  author={He, Xiang and Li, Chenxing and Wang, Jinting and Rong, Yan and Xie, Tianxin and Wang, Wenfu and Liu, Li and Yu, Dong},
  journal={arXiv preprint arXiv:2604.18187},
  year={2026}
}

@article{streamrag,
  title={Stream {RAG}: Instant and accurate spoken dialogue systems with streaming tool usage},
  author={Arora, Siddhant and Khan, Haidar and Sun, Kai and Dong, Xin Luna and Choudhary, Sajal and Moon, Seungwhan and Zhang, Xinyuan and Sagar, Adithya and Appini, Surya Teja and Patnaik, Kaushik and others},
  journal={arXiv preprint arXiv:2510.02044},
  year={2025}
}

@article{VoxMind,
  title={VoxMind: An End-to-End Agentic Spoken Dialogue System},
  author={Liang, Tianle and Chen, Yifu and Ji, Shengpeng and Chen, Yijun and Jia, Zhiyang and Lu, Jingyu and Zhuo, Fan and Pu, Xueyi and Li, Yangzhuo and Zhao, Zhou},
  journal={arXiv preprint arXiv:2604.15710},
  year={2026}
}

@inproceedings{AudioMCQ,
title={Measuring Audio's Impact on Correctness: Audio-Contribution-Aware Post-Training of Large Audio Language Models},
author={Haolin He and Xingjian Du and Renhe Sun and Zheqi Dai and Yujia Xiao and Mingru Yang and Jiayi Zhou and Xiquan Li and Zhengxi Liu and Zining Liang and Chunyat Wu and Qianhua He and Tan Lee and Xie Chen and Wei-Long Zheng and Weiqiang Wang and Mark D Plumbley and Jian liu and Qiuqiang Kong},
booktitle={The Fourteenth International Conference on Learning Representations},
year={2026},
}

@inproceedings{speechcraft,
  title={Speechcraft: A fine-grained expressive speech dataset with natural language description},
  author={Jin, Zeyu and Jia, Jia and Wang, Qixin and Li, Kehan and Zhou, Shuoyi and Zhou, Songtao and Qin, Xiaoyu and Wu, Zhiyong},
  booktitle={Proceedings of the 32nd ACM International Conference on Multimedia},
  pages={1255--1264},
  year={2024}
}

@inproceedings{superb,
  title     = {{SUPERB}: Speech Processing Universal PERformance Benchmark},
  author    = {Yang, Shu-wen and Chi, Po-Han and Chuang, Yung-Sung and Lai, Cheng-I Jeff and Lakhotia, Kushal and Lin, Yist Y and Liu, Andy T and Shi, Jiatong and Chang, Xuankai and Lin, Guan-Ting and Huang, Tzu-Hsien and Tseng, Wei-Cheng and Lee, Ko-tik and Liu, Da-Rong and Huang, Zili and Dong, Shuyan and Li, Shang-Wen and Watanabe, Shinji and Mohamed, Abdelrahman and Lee, Hung-yi},
  year      = {2021},
  booktitle = {Interspeech},
  pages     = {1194--1198}
}

@book{paralinguistics,
  title={Computational paralinguistics: emotion, affect and personality in speech and language processing},
  author={Schuller, Bj{\"o}rn and Batliner, Anton},
  year={2013},
  publisher={John Wiley \& Sons}
}

@article{llama32,
  title={The llama 3 herd of models},
  author={Grattafiori, Aaron and Dubey, Abhimanyu and Jauhri, Abhinav and Pandey, Abhinav and Kadian, Abhishek and Al-Dahle, Ahmad and Letman, Aiesha and Mathur, Akhil and Schelten, Alan and Vaughan, Alex and others},
  journal={arXiv preprint arXiv:2407.21783},
  year={2024}
}

@misc{gemma4,
  title={Gemma 4},
  author={{Google DeepMind}},
  year={2026},
  howpublished={\url{https://ai.google.dev/gemma/docs/core/model_card_4}}
}

@article{qwen2,
  title={Qwen2 Technical Report},
  author={Yang, An and Yang, Baosong and Hui, Binyuan and Zheng, Bo and Yu, Bowen and Zhou, Chang and Li, Chengpeng and Li, Chengyuan and Liu, Dayiheng and Huang, Fei and others},
  journal={arXiv preprint arXiv:2407.10671},
  year={2024}
}

@article{qwen25omni,
  title={Qwen2.5-Omni Technical Report},
  author={Xu, Jin and Guo, Zhifang and He, Jinzheng and Hu, Hangrui and He, Ting and Bai, Shuai and Chen, Keqin and Wang, Jialin and Fan, Yang and Dang, Kai and others},
  journal={arXiv preprint arXiv:2503.20215},
  year={2025}
}

@article{adamw,
  title={Decoupled weight decay regularization},
  author={Loshchilov, Ilya and Hutter, Frank},
  journal={arXiv preprint arXiv:1711.05101},
  year={2017}
}

@inproceedings{sgdr,
title={{SGDR}: Stochastic Gradient Descent with Warm Restarts},
author={Ilya Loshchilov and Frank Hutter},
booktitle={International Conference on Learning Representations},
year={2017},
}

@article{kimi,
  title={Kimi-audio technical report},
  author={Ding, Ding and Ju, Zeqian and Leng, Yichong and Liu, Songxiang and Liu, Tong and Shang, Zeyu and Shen, Kai and Song, Wei and Tan, Xu and Tang, Heyi and others},
  journal={arXiv preprint arXiv:2504.18425},
  year={2025}
}

@inproceedings{diffa,
  title={Diffa: Large language diffusion models can listen and understand},
  author={Zhou, Jiaming and Chen, Hongjie and Zhao, Shiwan and Kang, Jian and Li, Jie and Wang, Enzhi and Guo, Yujie and Sun, Haoqin and Wang, Hui and Kong, Aobo and others},
  booktitle={Proceedings of the AAAI Conference on Artificial Intelligence},
  volume={40},
  number={41},
  pages={35112--35120},
  year={2026}
}

@inproceedings{salmonn,
  title={Salmonn: Towards generic hearing abilities for large language models},
  author={Tang, Changli and Yu, Wenyi and Sun, Guangzhi and Chen, Xianzhao and Tan, Tian and Li, Wei and Lu, Lu and Ma, Zejun and Zhang, Chao},
  booktitle={International Conference on Learning Representations},
  volume={2024},
  pages={16607--16629},
  year={2024}
}

@article{baichuan,
  title={Baichuan-omni-1.5 technical report},
  author={Li, Yadong and Liu, Jun and Zhang, Tao and Chen, Song and Li, Tianpeng and Li, Zehuan and Liu, Lijun and Ming, Lingfeng and Dong, Guosheng and Pan, Da and others},
  journal={arXiv preprint arXiv:2501.15368},
  year={2025}
}

@article{Mellow,
  title={Mellow: a small audio language model for reasoning},
  author={Deshmukh, Soham and Dixit, Satvik and Singh, Rita and Raj, Bhiksha},
  journal={Advances in Neural Information Processing Systems},
  volume={38},
  pages={49292--49332},
  year={2026}
}

@article{qwen3-omni,
  title={Qwen3-omni technical report},
  author={Xu, Jin and Guo, Zhifang and Hu, Hangrui and Chu, Yunfei and Wang, Xiong and He, Jinzheng and Wang, Yuxuan and Shi, Xian and He, Ting and Zhu, Xinfa and others},
  journal={arXiv preprint arXiv:2509.17765},
  year={2025}
}
\bibliographystyle{iclr2027_conference}

\clearpage
\appendix
\printappendixtoc

\section{Aspect Definition}
\label{app:aspect-definition}

In PERE, we define a taxonomy of six perception aspects that cover the major perceptual dimensions of speech:
$\mathcal{A} = \{\alpha^{\mathrm{lex}}, \alpha^{\mathrm{int}}, \alpha^{\mathrm{emo}}, \alpha^{\mathrm{pro}}, \alpha^{\mathrm{flu}}, \alpha^{\mathrm{spk}}\}$. The detailed definitions are as follows:

\begin{promptbox}{Speech Perception Aspects}
1. Lexical & Semantic Content: key words, entities, literal meaning
2. Intent & Pragmatics: communicative goal, implied meaning grounded in speech
3. Emotion & Affect: emotion type and intensity
4. Prosody & Delivery: pitch, rhythm, stress, speaking rate
5. Fluency & Articulation: pauses, disfluencies, clarity
6. Speaker Traits: age, gender, accent, speaking style
\end{promptbox}

\section{Prompt Templates}
\label{app:prompt-templates}

\subsection{Aspect Selection Prompt}
\label{app:aspect-selection-prompt}

The following prompt is used to implement the aspect selection function $\phi$ during data curation with Qwen3-30B-A3B-Instruct-2507~\citep{qwen3}.

\begin{promptbox}{Aspect Selection Prompt}
You are an expert in speech understanding and data annotation.

Your task is to decide which aspect IDs (from 1 to 6) are NECESSARY to answer the given 
multiple-choice speech question.

Available aspects:
1. Lexical & Semantic Content: key words, entities, literal meaning
2. Intent & Pragmatics: communicative goal, implied meaning grounded in speech
3. Emotion & Affect: emotion type and intensity
4. Prosody & Delivery: pitch, rhythm, stress, speaking rate
5. Fluency & Articulation: pauses, disfluencies, clarity
6. Speaker Traits: age, gender, accent, speaking style

Input fields:
[Question]
{question}
[/Question]

[Choices]
{choices}
[/Choices]

[Answer]
{answer}
[/Answer]

[CoT]
{cot}
[/CoT]

Instructions:
- Select the MINIMAL set of aspects required to answer this question correctly.
- Use only IDs from 1 to 6.
- Prefer fewer aspects when possible.
- Output IDs in ascending order.
- Do not include any explanation.

Output format (STRICT; no extra text):
<aspects>IDs of selected aspects separated by commas</aspects>
\end{promptbox}

\subsection{Description Extraction Prompt}
\label{app:description-extraction-prompt}

The following prompt is used to implement the description extraction function $\psi$ during data curation with Qwen3-30B-A3B-Instruct-2507~\citep{qwen3}.

\begin{promptbox}{Description Extraction Prompt}
You are an expert speech annotation assistant.

You will receive:
1) A multiple-choice speech question and options.
2) The correct answer.
3) A chain-of-thought (CoT), which may contain:
   - descriptions of audio/speech signals,
   - reasoning about the question text,
   - references to final answer choice labels/options.

Task:
Extract and rewrite ONLY the information from the CoT that is directly grounded in the speech signal.
Do not add any information that is not stated in the CoT.

Keep:
- lexical content that is actually spoken in audio (keywords/entities/utterances),
- prosody, rhythm, intonation, stress, speaking rate,
- fluency/disfluency, pauses, articulation clarity,
- emotion/affect and intensity,
- speaker traits that are inferable from audio (e.g., accent, age/gender cues, style),
- pragmatic meaning only when inferable from spoken delivery/context in the audio.

Remove:
- question paraphrases and instructions,
- explicit option comparison logic tied to multiple-choice letters/numbers,
- statements like "therefore answer is X", "option B is correct",
- any text that depends on external world knowledge not present in audio evidence.

Output requirements:
- Write one concise paragraph in English.
- Focus on objective audio evidence.
- Do NOT mention "question", "options", "answer", "correct choice", or option IDs.
- Do NOT include XML tags inside the description itself.

Input:
[Question]
{question}
[/Question]

[Choices]
{choices}
[/Choices]

[Aspects]
{aspects}
[/Aspects]

[CoT]
{cot}
[/CoT]

[Answer]
{answer}
[/Answer]

Output format (STRICT; no extra text):
<description>your cleaned speech-signal-only description</description>
\end{promptbox}

\subsection{Reasoner and Filter Prompt}
\label{app:reasoner-filter-prompt}

The following prompt is used by the reasoning-sufficiency filter $\mathcal{M}_{\mathrm{filter}}$ and the Reasoner $\mathcal{M}_{\mathrm{reasoner}}$ to generate the final answer based on the speech description. Note that the blue-highlighted portion is omitted during open-ended evaluation.

\begin{promptbox}{Reasoner and Filter Prompt}
You are an expert in reasoning over speech descriptions.

You are given:
1) A description of the speech
2) A user query

Your task is to directly answer the user query based on the information in the description.

Speech description:
{description}

User query:
{query}

@Options:
- {o_1}
- {o_2}
- {o_3}
- {o_4}

Choose exactly one of the listed options. Reply with only the chosen option text; match the wording 
of that option as closely as possible.@
\end{promptbox}

\subsection{Perceiver Prompt}
\label{app:perceiver-prompt}

The following prompt is used by the Perceiver during perception-only SFT, QRPO training, and evaluation. Note that the blue-highlighted portion is omitted during the perceiver-blind and open-ended evaluation.

\begin{promptbox}{Perceiver Prompt}
Your task is to determine which aspects of speech the query depends on, and then extract detailed 
evidence from those aspects to support answering the query.

Given a user query, do:
1. Identify what information is REQUIRED to answer the query.
2. Determine the MINIMAL set of aspects that directly contain this information.
3. Provide concise, concrete evidence based ONLY on those aspects.

Available aspects:
1. Lexical & Semantic Content: key words, entities, literal meaning
2. Intent & Pragmatics: communicative goal, implied meaning grounded in speech
3. Emotion & Affect: emotion type and intensity
4. Prosody & Delivery: pitch, rhythm, stress, speaking rate
5. Fluency & Articulation: pauses, disfluencies, clarity
6. Speaker Traits: age, gender, accent, speaking style

IMPORTANT:
- You are NOT a question-answering system
- You do NOT respond to the user's query
- Your role is to provide a precise, evidence-based description of the speech
- Include ONLY information that is necessary for answering the query

Output Format:
<aspects>selected aspects</aspects><description>relevant evidence only</description>

User query:
{query}

@Please choose the answer from the following options: [{o_1}, {o_2}, {o_3}, {o_4}].@
\end{promptbox}

\subsection{Answer-preserving SFT Prompt}
\label{app:answer-preserving-sft-prompt}

The following prompt is used by the Perceiver during answer-preserving SFT.

\begin{promptbox}{Answer-preserving SFT Prompt}
Answer the user query based on the speech.
Wrap your answer strictly between the tags <answer> and </answer>.
Example: <answer>Your answer here</answer>

User query:
{query}

Please choose the answer from the following options: [{o_1}, {o_2}, {o_3}, {o_4}].
\end{promptbox}

\subsection{Judging Prompt}
\label{app:judging-prompt}

The following prompt is used by an LLM judge based on Qwen3-30B-A3B-Instruct-2507~\citep{qwen3} to evaluate system outputs on the AIR-Bench dataset. The \texttt{meta\_info} field is provided by AIR-Bench. To mitigate position bias, we evaluate each sample twice: once with the ground-truth answer assigned to Assistant 1 and the system output assigned to Assistant 2, and once with the assignments reversed. The final score is computed by averaging the two corresponding ratings.

\begin{promptbox}{Judging Prompt}
You are a helpful and precise assistant for checking the quality of the answer.

[Detailed Audio Description]
{meta_info}

[Question]
{query}

[The Start of Assistant 1s Answer]
{answer} or {gt_answer}
[The End of Assistant 1s Answer]

[The Start of Assistant 2s Answer]
{gt_answer} or {answer}
[The End of Assistant 2s Answer]

[System]
We would like to request your feedback on the performance of two AI assistants in response to the 
user question and audio description displayed above. AI assistants are provided with detailed audio 
descriptions and questions. Please rate the helpfulness, relevance, accuracy, and comprehensiveness 
of their responses. Each assistant receives an overall score on a scale of 1 to 10, where a higher score 
indicates better overall performance. Please output a single line containing only two values indicating 
the scores for Assistant 1 and 2, respectively. The two scores are separated by a space.
\end{promptbox}

\color{b}
\section{Unified MCQ Evaluation with a Shared Reasoner}
\label{app:unified-mcq}

To disentangle the contributions of PERE's training from those of the Reasoner and training data, we evaluate baseline SLMs under the same Reasoner and prompting setup as PERE. These baselines also include a variant fine-tuned on the same training data used for PERE. Specifically, all models are prompted to perform aspect selection and description generation using the prompt provided in Appendix~\ref{app:perceiver-prompt}, and the resulting descriptions are then fed to the same Reasoner to generate the final answers. The results are reported in Table~\ref{tab:unified-mcq}.

\begin{table}[ht]\color{b}
\caption{Unified MCQ evaluation with a shared Reasoner. All baselines are evaluated with the same Qwen3-30B-A3B-Instruct-2507 Reasoner, prompts, and scoring protocol as PERE.}
\label{tab:unified-mcq}
\begin{center}
\footnotesize
\begin{tabular}{@{}lcccccc@{}}
\toprule
\multirow{2}{*}{Model} & \multicolumn{2}{c}{MMAU} & \multicolumn{3}{c}{MMSU} & \multirow{2}{*}{MMAR} \\
\cmidrule(lr){2-3} \cmidrule(lr){4-6}
& Test-mini & Test & Per. & Rea. & Avg & \\
\midrule
Audio-Reasoner~\citep{audioreasoner}    & 58.56 & 58.63 & 34.63 & 64.92 & 49.37 & 39.46 \\
Audio Flamingo 3~\citep{audioflamingo}  & 64.86 & 61.33 & 43.65 & 71.32 & 57.08 & 53.40 \\
Baichuan-Omni~\citep{baichuan}          & 67.57 & 63.50 & 36.01 & 69.15 & 52.12 & 49.66 \\
DIFFA~\citep{diffa}                     & 61.56 & 60.17 & 40.85 & 68.27 & 54.13 & 43.54 \\
GAMA~\citep{gama}                       & 42.94 & 39.43 & 28.71 & 39.90 & 34.15 & 31.97 \\
Kimi-Audio~\citep{kimi}                 & 69.97 & 63.37 & 43.01 & 75.21 & 58.64 & 48.98 \\
Mellow~\citep{Mellow}                   & 40.24 & 42.82 & 26.08 & 49.59 & 37.53 & 38.44 \\
Qwen2-Audio-Instruct~\citep{qwen2audio} & 57.36 & 45.87 & 30.46 & 57.46 & 43.53 & 35.71 \\
Qwen2.5-Omni-3B~\citep{qwen25omni}      & 61.56 & 59.57 & 41.01 & 66.47 & 53.39 & 46.94 \\
Qwen2.5-Omni-7B~\citep{qwen25omni}      & 65.77 & 65.87 & 45.59 & 74.36 & 59.58 & 50.34 \\
SALMONN~\citep{salmonn}                 & 50.15 & 50.13 & 27.48 & 51.92 & 39.31 & 36.39 \\
Qwen2.5-Omni-7B (Fine-tuned)            & 70.87 & 67.77 & 45.74 & 73.51 & 59.21 & 52.72 \\
\midrule
\textbf{PERE (Ours)} & \textbf{74.47} & \textbf{69.73} & \textbf{48.01} & \textbf{80.36} & \textbf{63.16} & \textbf{64.93} \\
\bottomrule
\end{tabular}
\end{center}
\end{table}

As shown in Table~\ref{tab:unified-mcq}, PERE achieves the best performance across all benchmarks under this unified protocol. Fine-tuning Qwen2.5-Omni-7B on the same training data yields modest improvements but still substantially underperforms PERE, particularly on MMAR. These results demonstrate the effectiveness of PERE's training approach and suggest that its performance gains cannot be attributed solely to the choice of Reasoner or training data.
\color{black}

\section{Using Different Perceiver in PERE}
\label{app:different-perceiver}

To assess whether the gains of PERE depend on a specific backbone, we keep the Reasoner fixed to Qwen3-30B-A3B-Instruct-2507~\citep{qwen3} and instantiate the Perceiver with three representative SLMs: Qwen2.5-Omni-7B~\citep{qwen25omni}, Qwen2.5-Omni-3B~\citep{qwen25omni}, and Qwen2-Audio-Instruct~\citep{qwen2audio}. All Perceivers are trained with the same PERE pipeline and evaluated under the same protocol as Table~\ref{tab:main-results}. As shown in Tables~\ref{tab:app-qwen25omni-7b},~\ref{tab:app-qwen25omni-3b}, and~\ref{tab:app-qwen2audio}, applying PERE consistently improves performance over the corresponding direct-response SLM across MMAU, MMSU, MMAR, and AIR-Bench under both the conventional MCQ and perceiver-blind settings. Notably, fine-tuning each SLM on the same training data used by PERE yields only modest gains and still falls short of the full PERE pipeline, suggesting that the performance improvements are not merely attributable to additional training data, but rather to the proposed query-oriented and reasoning-aware perception paradigm. Taken together, these results demonstrate that the benefits of PERE are not tied to a single SLM architecture, highlighting the robustness and generalizability of the PERE framework.

\begin{table}[ht]
\caption{Performance of PERE with Qwen2.5-Omni-7B as the Perceiver.}
\label{tab:app-qwen25omni-7b}
\begin{center}
\footnotesize
\begin{tabular}{@{}lccccccc@{}}
\toprule
\multirow{2}{*}{Variant} & \multicolumn{2}{c}{MMAU} & \multicolumn{3}{c}{MMSU} & \multirow{2}{*}{MMAR} & \multirow{2}{*}{\makecell{AIR\\Bench}} \\
\cmidrule(lr){2-3} \cmidrule(lr){4-6}
& Test-mini & Test & Per. & Rea. & Avg & & \\
\midrule
\multicolumn{8}{c}{\textbf{Conventional MCQ Setting}} \\
\midrule
Qwen2.5-Omni-7B                   & 70.57 & 68.90 & 42.50 & 79.83 & 60.57 & 59.86 & -- \\
Qwen2.5-Omni-7B (Fine-tuned)      & 72.07 & 68.67 & 44.64 & 79.96 & 61.28 & 59.86 & -- \\    
Qwen2.5-Omni-7B + Reasoner        & 65.77 & 65.87 & 45.59 & 74.36 & 59.59 & 50.34 & -- \\
\quad + Perception-only SFT       & 70.27 & 68.33 & 45.85 & 78.88 & 61.84 & 57.82 & -- \\
\qquad + Answer-preserving SFT    & 71.17 & 69.33 & 47.01 & 78.36 & 62.16 & 59.52 & -- \\
\qquad \quad + QRPO (PERE) & \textbf{74.47} & \textbf{69.73} & \textbf{48.01} & \textbf{80.36} & \textbf{63.16} & \textbf{64.93} & -- \\
\bottomrule
\toprule
\multicolumn{8}{c}{\textbf{Perceiver-Blind Setting (MMAU, MMSU, and MMAR) and Open-Ended Setting (AIR-Bench)}} \\
\midrule
Qwen2.5-Omni-7B                   & 58.86 & 49.77 & 46.76 & 75.13 & 60.50 & 47.96 & 7.79 \\
Qwen2.5-Omni-7B (Fine-tuned)      & 60.66 & 52.00 & 46.24 & 73.76 & 59.56 & 48.64 & 7.10 \\    
Qwen2.5-Omni-7B + Reasoner        & 59.16 & 57.53 & 46.23 & 75.54 & 60.98 & 48.30 & 8.06 \\
\quad + Perception-only SFT       & 62.46 & 58.73 & 47.51 & 78.01 & 62.81 & 52.38 & 8.22 \\
\qquad + Answer-preserving SFT    & 62.46 & 59.00 & 46.97 & 79.18 & 63.12 & 55.44 & 8.23 \\
\qquad \quad + QRPO (PERE) & \textbf{65.47} & \textbf{60.97} & \textbf{48.57} & \textbf{80.60} & \textbf{64.14} & \textbf{57.14} & \textbf{8.32} \\
\bottomrule
\end{tabular}
\end{center}
\end{table}

\begin{table}[ht]
\caption{Performance of PERE with Qwen2.5-Omni-3B as the Perceiver.}
\label{tab:app-qwen25omni-3b}
\begin{center}
\footnotesize
\begin{tabular}{@{}lccccccc@{}}
\toprule
\multirow{2}{*}{Variant} & \multicolumn{2}{c}{MMAU} & \multicolumn{3}{c}{MMSU} & \multirow{2}{*}{MMAR} & \multirow{2}{*}{\makecell{AIR\\Bench}} \\
\cmidrule(lr){2-3} \cmidrule(lr){4-6}
& Test-mini & Test & Per. & Rea. & Avg & & \\
\midrule
\multicolumn{8}{c}{\textbf{Conventional MCQ Setting}} \\
\midrule
Qwen2.5-Omni-3B                   & --    & --    & 42.37 & 72.76 & 56.83 & 53.74 & -- \\
Qwen2.5-Omni-3B (Fine-tuned)      & 63.56 & 64.40 & 44.40 & 73.22 & 57.87 & 52.59 & -- \\
Qwen2.5-Omni-3B + Reasoner        & 61.56 & 59.57 & 41.01 & 66.47 & 53.39 & 46.94 & -- \\
\quad + Perception-only SFT       & 66.46 & 65.53 & 41.15 & 75.23 & 57.66 & 51.70 & -- \\
\qquad + Answer-preserving SFT    & 66.97 & 65.67 & 42.21 & 76.76 & 58.93 & 53.40 & -- \\
\qquad \quad + QRPO (PERE) & \textbf{69.97} & \textbf{66.77} & \textbf{44.97} & \textbf{77.02} & \textbf{60.50} & \textbf{55.10} & -- \\
\bottomrule
\toprule
\multicolumn{8}{c}{\textbf{Perceiver-Blind Setting (MMAU, MMSU, and MMAR) and Open-Ended Setting (AIR-Bench)}} \\
\midrule
Qwen2.5-Omni-3B                   & 55.56 & 51.23 & 45.51 & 73.95 & 59.28 & 44.90 & 7.27 \\
Qwen2.5-Omni-3B (Fine-tuned)      & 57.36 & 54.17 & 46.29 & 78.83 & 62.98 & 50.20 & 7.88 \\    
Qwen2.5-Omni-3B + Reasoner        & 54.95 & 51.13 & 42.51 & 73.53 & 57.55 & 45.92 & 7.73 \\
\quad + Perception-only SFT       & 57.36 & 55.77 & 44.85 & 75.98 & 60.07 & 45.67 & 7.88 \\
\qquad + Answer-preserving SFT    & 58.86 & 56.87 & 47.33 & 78.61 & 61.50 & 48.64 & 8.00 \\
\qquad \quad + QRPO (PERE) & \textbf{59.46} & \textbf{57.37} & \textbf{48.72} & \textbf{79.26} & \textbf{63.51} & \textbf{53.40} & \textbf{8.02} \\
\bottomrule
\end{tabular}
\end{center}
\end{table}

\begin{table}[ht]
\caption{Performance of PERE with Qwen2-Audio-Instruct as the Perceiver.}
\label{tab:app-qwen2audio}
\begin{center}
\footnotesize
\begin{tabular}{@{}lccccccc@{}}
\toprule
\multirow{2}{*}{Variant} & \multicolumn{2}{c}{MMAU} & \multicolumn{3}{c}{MMSU} & \multirow{2}{*}{MMAR} & \multirow{2}{*}{\makecell{AIR\\Bench}} \\
\cmidrule(lr){2-3} \cmidrule(lr){4-6}
& Test-mini & Test & Per. & Rea. & Avg & & \\
\midrule
\multicolumn{8}{c}{\textbf{Conventional MCQ Setting}} \\
\midrule
Qwen2-Audio-Instruct                   & 55.26 & 55.37 & 39.02 & 68.90 & 53.27 & 32.31 & -- \\
Qwen2-Audio-Instruct (Fine-tuned)      & 62.16 & 63.17 & 46.24 & 71.83 & 57.58 & 44.62 & -- \\    
Qwen2-Audio-Instruct + Reasoner        & 57.36 & 45.87 & 30.46 & 57.46 & 43.53 & 35.71 & -- \\
\quad + Perception-only SFT            & 62.46 & 61.87 & 46.23 & 73.42 & 59.81 & 45.09 & -- \\
\qquad + Answer-preserving SFT         & 65.47 & 64.27 & 46.08 & 75.45 & 60.30 & 47.28 & -- \\
\qquad \quad + QRPO (PERE) & \textbf{68.17} & \textbf{66.73} & \textbf{48.06} & \textbf{76.74} & \textbf{61.96} & \textbf{50.34} & -- \\
\bottomrule
\toprule
\multicolumn{8}{c}{\textbf{Perceiver-Blind Setting (MMAU, MMSU, and MMAR) and Open-Ended Setting (AIR-Bench)}} \\
\midrule
Qwen2-Audio-Instruct                  & 54.65 & 47.20 & 43.82 & 72.58 & 57.75 & 38.44 & 7.61 \\
Qwen2-Audio-Instruct (Fine-tuned)     & 54.35 & 53.37 & 45.18 & 73.57 & 58.09 & 46.95 & 7.83 \\    
Qwen2-Audio-Instruct + Reasoner       & 48.65 & 45.60 & 38.09 & 66.80 & 51.97 & 35.37 & 6.59 \\
\quad + Perception-only SFT           & 56.16 & 54.63 & 40.92 & 72.42 & 55.41 & 45.20 & 7.49 \\
\qquad + Answer-preserving SFT        & 59.76 & 56.63 & 42.91 & 76.34 & 58.74 & 46.26 & 7.80 \\
\qquad \quad + QRPO (PERE) & \textbf{60.36} & \textbf{58.27} & \textbf{46.12} & \textbf{78.13} & \textbf{61.62} & \textbf{50.68} & \textbf{7.97} \\
\bottomrule
\end{tabular}
\end{center}
\end{table}

\section{Using Different Reasoner in PERE}
\label{app:different-reasoner}

A key advantage of PERE is its modular design: the Reasoner can be replaced with arbitrary off-the-shelf LLMs without retraining the Perceiver, thereby leveraging the strongest available reasoning capabilities as LLMs continue to advance. To validate this flexibility, we fix the Perceiver to the default PERE checkpoint trained with Qwen2.5-Omni-7B~\citep{qwen25omni} and swap only the Reasoner among several representative LLMs, including Gemma-4-26B-A4B-it~\citep{gemma4}, Llama-3.2-3B-Instruct~\citep{llama32}, Qwen2-7B-Instruct~\citep{qwen2}, and Qwen3-30B-A3B-Instruct-2507~\citep{qwen3}. All results are reported under the same evaluation protocol as Table~\ref{tab:main-results}. As shown in Table~\ref{tab:app-different-reasoner}, overall performance varies with the choice of Reasoner, confirming that downstream reasoning quality directly affects the final system output. Notably, replacing the default Reasoner with Gemma-4-26B-A4B-it yields stronger results on MMAU under the MCQ setting and MMSU under the perceiver-blind setting, further improving upon the already competitive performance achieved with Qwen3-30B-A3B-Instruct-2507. The above results indicate that, once optimized, the Perceiver generalizes effectively to previously unseen LLMs at inference time without requiring additional retraining. Furthermore, the plug-and-play nature of PERE highlights its long-term scalability: as more capable LLMs become available, the framework can directly leverage their enhanced reasoning abilities without requiring any modification or retraining of the perception module.

\begin{table}[t]
\caption{Performance of PERE with different Reasoners.}
\label{tab:app-different-reasoner}
\begin{center}
\footnotesize
\begin{tabular}{@{}lccccccc@{}}
\toprule
\multirow{2}{*}{Reasoner} & \multicolumn{2}{c}{MMAU} & \multicolumn{3}{c}{MMSU} & \multirow{2}{*}{MMAR} & \multirow{2}{*}{\makecell{AIR\\Bench}} \\
\cmidrule(lr){2-3} \cmidrule(lr){4-6}
& Test-mini & Test & Per. & Rea. & Avg & & \\
\midrule
\multicolumn{8}{c}{\textbf{Conventional MCQ Setting}} \\
\midrule
Gemma-4-26B-A4B-it           & \textbf{75.37} & 69.63 & 47.52 & 80.08 & 63.01 & 61.90 & -- \\
Llama-3.2-3B-Instruct        & 64.56 & 63.03 & 45.48 & 76.40 & 60.45 & 54.42 & -- \\
Qwen2-7B-Instruct            & 72.67 & 66.70 & 44.46 & 78.07 & 60.72 & 58.84 & -- \\
Qwen3-30B-A3B-Instruct-2507  & 74.47 & \textbf{69.73} & \textbf{48.01} & \textbf{80.36} & \textbf{63.16} & \textbf{64.93} & -- \\
\bottomrule
\toprule
\multicolumn{8}{c}{\textbf{Perceiver-Blind Setting (MMAU, MMSU, and MMAR) and Open-Ended Setting (AIR-Bench)}} \\
\midrule
Gemma-4-26B-A4B-it           & 61.86 & 55.20 & \textbf{52.45} & \textbf{81.43} & \textbf{67.61} & 54.76 & 8.04 \\
Llama-3.2-3B-Instruct        & 57.66 & 57.27 & 45.81 & 73.69 & 59.30 & 50.34 & 7.48 \\
Qwen2-7B-Instruct            & 62.46 & 58.17 & 44.31 & 77.25 & 60.26 & 51.02 & 7.89 \\
Qwen3-30B-A3B-Instruct-2507  & \textbf{65.47} & \textbf{60.97} & 48.57 & 80.60 & 64.14 & \textbf{57.14} & \textbf{8.32} \\
\bottomrule
\end{tabular}
\end{center}
\end{table}

\section{Ablation Study on Data Strategy}
\label{app:ablation-data}

We ablate two key design choices in our data curation pipeline: the reasoning-sufficiency filter and the weak-to-strong training data partition. Specifically, the reasoning-sufficiency filter $\mathcal{M}_{\mathrm{filter}}$ retains only samples whose generated descriptions are sufficient for a separate model to recover the correct answer. This step ensures that the Perceiver is supervised with descriptions that genuinely support downstream reasoning, rather than descriptions that omit critical speech evidence or contain spurious cues. As shown in Table~\ref{tab:ablation-data}, removing this filter and training on all curated samples degrades performance across benchmarks, indicating that not every automatically extracted description provides equally reliable supervision. By filtering out low-quality samples, PERE improves the quality of the training signal and better aligns the Perceiver's learning objective with downstream reasoning.

Regarding the training data partition, we compare our default weak-to-strong strategy with a mixed alternative that uses both weak- and strong-audio-contribution samples for both SFT and RL. 
As shown in the bottom of Table~\ref{tab:ablation-data}, under the mixed setting, overall performance drops slightly across all benchmarks, with a more noticeable gap on MMAU and MMAR. This observation is consistent with AudioMCQ~\citep{AudioMCQ}, which first proposed partitioning training data by audio-contribution difficulty and demonstrated the benefits of a weak-to-strong training strategy over uniformly mixing all samples. We attribute this to the differing roles of the two training stages: the weak subset provides relatively accessible supervision for learning the basic perception behavior and output format during SFT, while the strong subset exposes the Perceiver to samples that more heavily depend on speech evidence during RL, encouraging query-oriented and reasoning-aware perception.

\begin{table}[t]
\caption{Ablation study on training data strategies. Results on MMAU, MMSU, and MMAR are reported under the MCQ setting.}
\label{tab:ablation-data}
\begin{center}
\footnotesize
\begin{tabular}{@{}lccccccc@{}}
\toprule
\multirow{2}{*}{Variant} & \multicolumn{2}{c}{MMAU} & \multicolumn{3}{c}{MMSU} & \multirow{2}{*}{MMAR} & \multirow{2}{*}{\makecell{AIR\\Bench}} \\
\cmidrule(lr){2-3} \cmidrule(lr){4-6}
& Test-mini & Test & Per. & Rea. & Avg & & \\
\midrule
\multicolumn{8}{c}{\textbf{Reasoning-Sufficiency Filter}} \\
\midrule
w/o $\mathcal{M}_{\mathrm{filter}}$ & 71.47 & 69.53 & 46.45 & 79.75 & 62.58 & 62.14 & 8.20 \\
w/ $\mathcal{M}_{\mathrm{filter}}$ (PERE) & \textbf{74.47} & \textbf{69.73} & \textbf{48.01} & \textbf{80.36} & \textbf{63.16} & \textbf{64.93} & \textbf{8.32} \\
\midrule
\multicolumn{8}{c}{\textbf{Training Data Partition}} \\
\midrule
Mixed weak and strong & 73.27 & 69.10 & 47.62 & 79.71 & 63.15 & 62.59 & 8.26 \\
Weak-to-strong (PERE) & \textbf{74.47} & \textbf{69.73} & \textbf{48.01} & \textbf{80.36} & \textbf{63.16} & \textbf{64.93} & \textbf{8.32} \\
\bottomrule
\end{tabular}
\end{center}
\end{table}

\section{Reward Curves in QRPO}
\label{app:reward-curves}

\begin{figure}[ht]
  \centering
  \includegraphics[width=\linewidth]{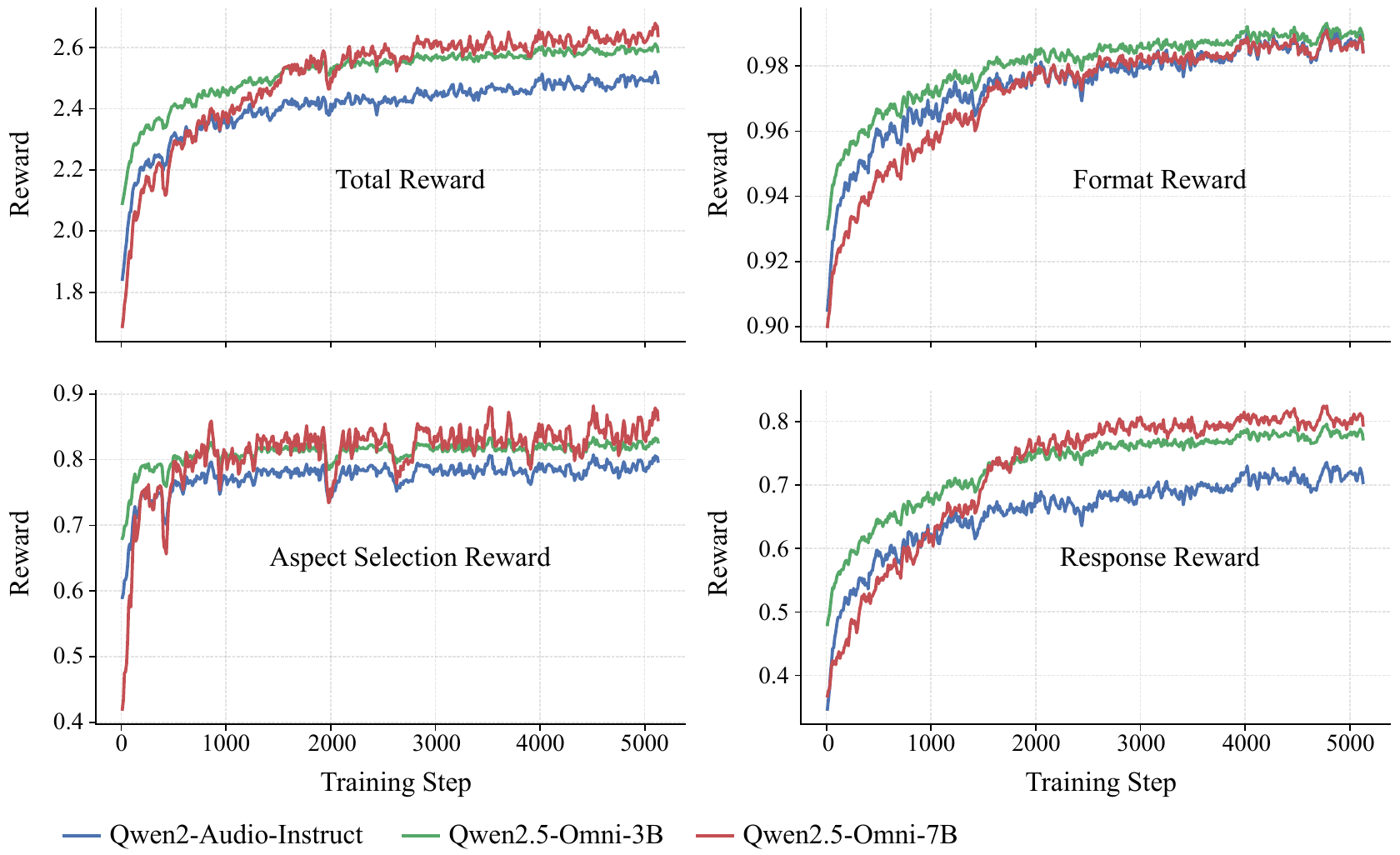}
  \caption{Reward curves during QRPO training. \textcolor{b}{The Total Reward is calculated as the unweighted sum of the three individual reward components.}}
  \label{fig:qrpo-reward-curves}
\end{figure}

Figure~\ref{fig:qrpo-reward-curves} illustrates the reward trajectories during QRPO training for PERE with different Perceivers: Qwen2-Audio-Instruct, Qwen2.5-Omni-3B, and Qwen2.5-Omni-7B. For each model, we report the total reward along with the three reward components used in QRPO: the format reward $R_{\mathrm{fmt}}$, aspect selection reward $R_{\mathrm{asp}}$, and response reward $R_{\mathrm{rsp}}$.

As shown in Figure~\ref{fig:qrpo-reward-curves}, the format reward remains consistently high throughout training ($\geq 0.9$), indicating that the structured output format learned during SFT is effectively preserved during RL training. In contrast, both the aspect selection reward and the response reward exhibit a steady upward trend over the course of training, suggesting that the Perceiver progressively improves its ability to identify query-oriented perceptual aspects and generate descriptions that better support downstream reasoning. As these reward components improve, the total reward increases correspondingly, demonstrating stable and effective optimization of QRPO across different Perceiver backbones.

% \section{Ablation Study on Reward Weights}
% \label{app:ablation-reward-weights}

\section{Aspect Selection Accuracy and Description Quality}
\label{app:aspect-accuracy}

The Perceiver in PERE is trained to perform query-oriented and reasoning-aware perception, which requires determining both what information should be perceived to answer a given query and how the perceived evidence should be described to facilitate downstream reasoning. To evaluate these capabilities more directly, we design a dedicated experiment to assess aspect selection accuracy and description quality. Specifically, we use the validation part of $\mathcal{D}_{\mathrm{PERE}}^{\mathrm{strong}}$ (described in Section~\ref{sec:training_corpora}) for evaluation. For aspect selection, we compute the macro-F1 score between the aspects predicted by the model and the ground-truth aspects, which reflects the model's ability to identify the perceptual aspects most relevant to the given query. For description quality, we feed the model-generated descriptions into the same Reasoner used in PERE to obtain the final answers. The accuracy between these predicted answers and the ground-truth answers serves as a proxy for description quality, measuring how effectively the generated descriptions support downstream reasoning.

\begin{figure}[t]
    \centering
    \includegraphics[width=\linewidth]{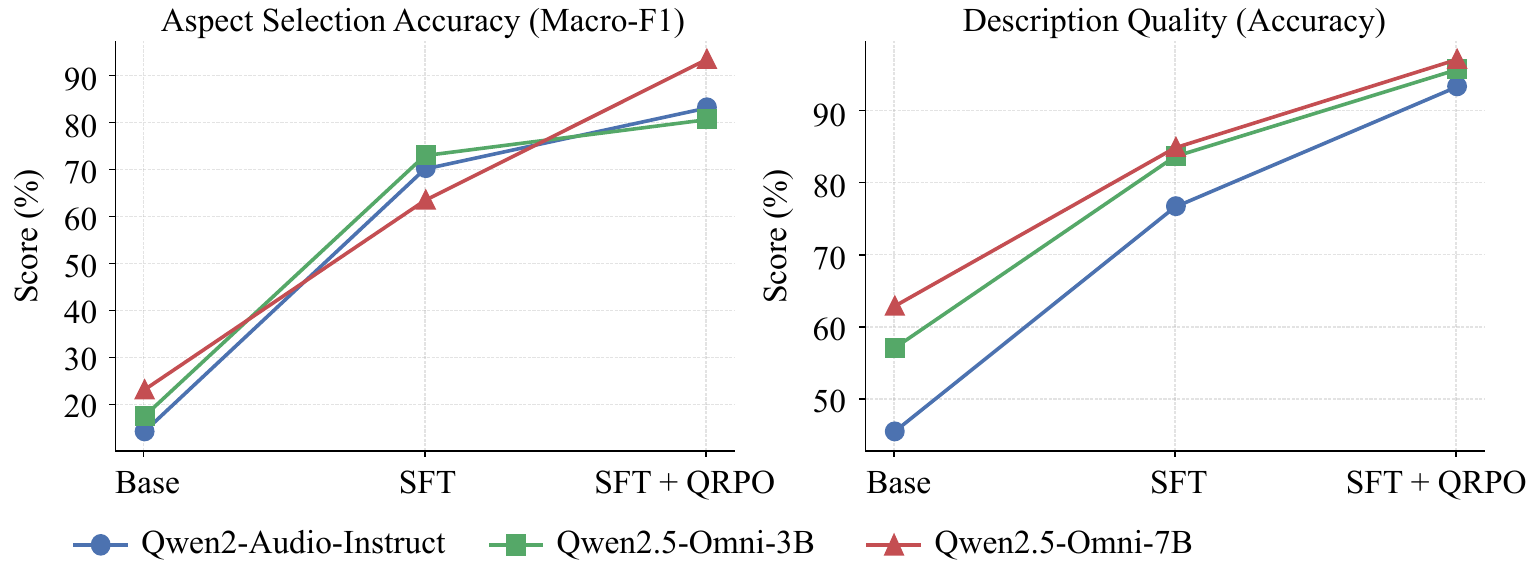}
    \caption{Visualization of aspect selection accuracy and description quality.}
    \label{fig:aspect-description-quality}
\end{figure}

The visualizations of aspect selection accuracy and description quality are presented in Figure~\ref{fig:aspect-description-quality}. Specifically, we compare three model variants: the base model without PERE-style training, the model after PERE's SFT stage, and the fully trained PERE model after both SFT and QRPO training. This comparison allows us to examine how each training stage contributes to query-oriented aspect selection and the generation of reasoning-aware descriptions. As shown in Figure~\ref{fig:aspect-description-quality}, regardless of which model is used as the Perceiver, both aspect selection accuracy and description quality improve substantially after the SFT stage. These metrics are further enhanced following QRPO training. These results suggest that the original base models possess limited capability for query-oriented and reasoning-aware perception. In contrast, after SFT and QRPO training, the PERE Perceiver becomes significantly more effective at identifying query-relevant perceptual aspects and generating high-quality descriptions, thereby providing stronger support for downstream reasoning.

\color{b}
\begin{table}[ht]\color{b}
  \caption{Description faithfulness evaluation.}
  \label{tab:description-faithfulness}
  \begin{center}
  \footnotesize
  \begin{tabular}{@{}lccccc@{}}
  \toprule
  \multirow{2}{*}{Model} & \multirow{2}{*}{Human Evaluation} & \multicolumn{4}{c}{Model-based Evaluation} \\
  \cmidrule(lr){3-6}
  & & MMAU & MMSU & MMAR & AIR-Bench \\
  \midrule
  Qwen2.5-Omni-7B      & 3.26          & 3.83          & 3.73 & 3.52          & 4.40 \\
  \textbf{PERE (Ours)} & \textbf{3.98} & \textbf{4.05} & \textbf{4.07} & \textbf{4.15} & \textbf{4.54} \\
  \bottomrule
  \end{tabular}
  \end{center}
\end{table}  
To evaluate the audio faithfulness of the generated descriptions independently of the Reasoner's answer accuracy, we conduct both human and multimodal model-based evaluations. Specifically, for the human evaluation, we randomly sample 10 audio clips from the benchmarks and generate descriptions for each clip using both Qwen2.5-Omni-7B and PERE, resulting in 20 descriptions in total. We invite 10 human annotators to independently rate each description on a 1–5 scale, with higher scores indicating greater accuracy with respect to the audio. Importantly, the evaluation focuses exclusively on the factual accuracy of the described content, rather than its comprehensiveness, allowing us to assess description faithfulness without conflating it with coverage. In addition, we conduct a multimodal model-based evaluation, using Qwen3-Omni-30B-A3B-Instruct to assess descriptions for all samples across the benchmarks under the same evaluation criterion.

As shown in Table~\ref{tab:description-faithfulness}, PERE consistently achieves higher description accuracy than the baseline in both human and multimodal model-based evaluations. These findings provide independent evidence that PERE generates descriptions that are more faithful to the input audio, rather than merely producing descriptions that are simply easier for the Reasoner to map to an answer.
\color{black}

\section{Experiment on Long Audio}
\label{app:long-audio}

Existing speech understanding benchmarks mostly contain relatively short clips. To evaluate whether query-oriented and reasoning-aware perception remains effective when the input speech is longer, we construct \textbf{LongSpeechBench-20s}, a subset of 424 speech samples whose duration is at least 20 seconds. Specifically, we collect all speech samples with duration $\geq 20$\,s from the MMAU Test-mini, MMSU, and MMAR benchmarks used in our main evaluation, yielding 135, 147, and 142 samples, respectively. All models are evaluated under the perceiver-blind setting.

As shown in Table~\ref{tab:long-speech-bench}, speech understanding becomes substantially more challenging when processing longer audio inputs. Nevertheless, PERE achieves the highest average accuracy of 60.14\%, outperforming all existing SLMs. These results confirm that PERE can effectively avoid distraction from irrelevant content and selectively focus on the portions of long speech that are most relevant to the given query. Although the absolute performance on LongSpeechBench-20s is lower than that on the full benchmarks reported in Table~\ref{tab:main-results}, PERE consistently maintains its advantage over existing SLMs, demonstrating the effectiveness of our proposed PERE for long-form speech understanding.

\begin{table}[ht]
\caption{Results on LongSpeechBench-20s under the perceiver-blind setting. The benchmark contains 424 speech samples ($\geq 20$\,s) drawn from MMAU Test-mini, MMSU, and MMAR.}
\label{tab:long-speech-bench}
\begin{center}
\footnotesize
\begin{tabular}{@{}lcccc@{}}
\toprule
\multirow{2}{*}{Method} & \multirow{2}{*}{MMAU} & \multirow{2}{*}{MMSU} & \multirow{2}{*}{MMAR} & \multirow{2}{*}{Avg} \\
& & & & \\
\midrule
Audio-Reasoner~\citep{audioreasoner}       & 58.52 & 62.59 & 53.52 & 58.25 \\
Audio-Flamingo-3~\citep{audioflamingo}     & 56.30 & 57.82 & 51.41 & 55.19 \\
Baichuan-Omni-1.5~\citep{baichuan}         & 54.07 & 56.46 & 48.59 & 53.07 \\
DIFFA~\citep{diffa}                        & 48.15 & 43.54 & 34.51 & 41.98 \\
GAMA~\citep{gama}                          & 23.70 & 29.25 & 19.72 & 24.29 \\
Kimi-Audio~\citep{kimi}                    & 57.04 & 52.38 & 47.18 & 52.12 \\
Mellow~\citep{Mellow}                      & 33.33 & 36.73 & 32.39 & 34.20 \\
Qwen2-Audio-7B-Instruct~\citep{qwen2audio} & 57.78 & 54.42 & 39.44 & 50.47 \\
Qwen2.5-Omni-3B~\citep{qwen25omni}         & 54.81 & 48.30 & 43.66 & 48.82 \\
Qwen2.5-Omni-7B~\citep{qwen25omni}         & 58.52 & 54.42 & 45.77 & 52.83 \\
SALMONN~\citep{salmonn}                    & 56.30 & 41.50 & 38.73 & 45.28 \\
\midrule
\textbf{PERE (Ours)} & \textbf{59.26} & \textbf{66.67} & \textbf{54.23} & \textbf{60.14} \\
\bottomrule
\end{tabular}
\end{center}
\end{table}

\color{b}
\section{Latency and Tokens per Query}
\label{app:latency-tokens}

In this section, we analyze the inference efficiency of PERE in terms of wall-clock latency and the number of generated tokens per query. We report the average results on MMAU. All measurements are conducted on a single NVIDIA H100 GPU with batch size~1. We compare PERE against two baselines: Qwen2.5-Omni-7B~\citep{qwen25omni}, an end-to-end direct model that performs implicit perception, and Captions + Reasoner, which uses Qwen3-Captioner~\citep{qwen3-omni} to generate query-agnostic captions and passes them to the same Reasoner used in PERE.

\begin{table}[ht]\color{b}
\caption{Average latency and generated tokens per query.}
\label{tab:latency-tokens}
\begin{center}
\footnotesize
\begin{tabular}{@{}lcccccc@{}}
\toprule
\multirow{2}{*}{Method} & \multicolumn{3}{c}{Latency (Seconds / Query)} & \multicolumn{3}{c}{Tokens / Query} \\
\cmidrule(lr){2-4} \cmidrule(lr){5-7}
& Perceiver & Reasoner & Total & Perceiver & Reasoner & Total \\
\midrule
Qwen2.5-Omni-7B             & --    & --   & 0.17  & --     & --   & 5.53 \\
Generic Captions + Reasoner & 20.28 & 0.42 & 20.70 & 508.47 & 7.32 & 515.79 \\
\textbf{PERE (Ours)}        & 1.28  & 0.29 & 1.57  & 99.50  & 5.74 & 105.24 \\
\bottomrule
\end{tabular}
\end{center}
\end{table}

As shown in Table~\ref{tab:latency-tokens}, the end-to-end baseline is the most efficient, requiring only 0.17\,s and 5.53 tokens per query, since it produces the answer in a single decoding pass. In contrast, both modular pipelines incur additional cost from an intermediate textual representation. Importantly, this cost is strongly correlated with the length of the generated description: a longer perception output increases the Perceiver's own decoding latency and, at the same time, enlarges the context that the Reasoner must process, thereby also raising Reasoner latency.

Specifically, Qwen3-Captioner produces verbose, query-agnostic captions (508.47 tokens on average), leading to a Perceiver latency of 20.28\,s/query. PERE instead generates concise, query-oriented and reasoning-aware descriptions (99.50 tokens), reducing Perceiver latency to 1.28\,s/query. The shorter description also yields a lower Reasoner latency (0.29\,s vs.\ 0.42\,s). Overall, PERE is substantially faster and more token-efficient than the query-agnostic baseline, while remaining slower than the end-to-end implicit-perception baseline.
\color{black}

\section{Case Study}
\label{app:case-study}

The preceding experiments quantify the effectiveness of PERE through performance metrics. To provide further insight into the model's behavior, we present case studies under both the conventional MCQ setting, where candidate answer options are available, and the perceiver-blind setting, where only the user query is provided. Through these case studies, we demonstrate that PERE dynamically selects different perceptual aspects according to the query (see Section~\ref{app:case-study-aspect}), generates descriptions that better facilitate downstream reasoning (see Section~\ref{app:case-study-comparison}), and, owing to its modular design, makes perception errors interpretable and traceable to downstream reasoning failures (see Section~\ref{app:case-study-error}).

\subsection{Query-Oriented Aspect Selection}
\label{app:case-study-aspect}

The following examples use the same speech clip paired with two different queries, under the MCQ and perceiver-blind settings respectively. They illustrate how the Perceiver selects different perception aspects and generates distinct descriptions depending on the information required by each query.

\begin{casebox}{Case 1a: Query-Oriented Aspect Selection (MCQ setting)}
\casefield{Speech:}{Multi-speaker conversational dialogue}
\casefield{Query A:}{Identify the emotion of each speaker.}
\caseoptions{Options (Query A):}{A. third speaker show neutral and joy\par
B. first speaker shows sadness, neutral, and joy; others are neutral\par
C. first and second speakers show joy, others are neutral\par
D. third and fourth speakers show joy, others are neutral}
\casefield{Ground Truth (Query A):}{A. third speaker show neutral and joy}
\casefield{Selected Aspects (Query A):}{3 (Emotion \& Affect), 4 (Prosody \& Delivery)}
\casefield{Description (Query A):}{The first speaker, a young female, delivers her lines with a normal pitch and high volume, conveying sadness through a subdued tone and deliberate pacing, followed by neutral delivery in her subsequent utterances. The second speaker, an older female, speaks with a calm, steady pitch and moderate volume, maintaining a neutral tone throughout. The third speaker, a young male, exhibits a consistently high pitch and energetic delivery, particularly in his repeated exclamation of ``Great, look!'' with clear joy and excitement. The fourth speaker, another young male, speaks with a neutral pitch and moderate volume, delivering his lines without emotional inflection.}
\casefield{Predicted Answer (Query A):}{A. third speaker show neutral and joy}
\casebreak
\casefield{Query B:}{What workplace is mentioned in the dialogue?}
\caseoptions{Options (Query B):}{A. Central Perk\par
B. Szechuan Dragon\par
C. Moondance Diner\par
D. Irving Benson Memorial Highway}
\casefield{Ground Truth (Query B):}{B. Szechuan Dragon}
\casefield{Selected Aspects (Query B):}{1 (Lexical \& Semantic Content)}
\casefield{Description (Query B):}{A young female speaker delivers the utterance ``Because I don't work at the Szechuan Dragon,'' with clear articulation and a rising intonation on ``Szechuan Dragon,'' followed by a brief pause and a shift in pitch on ``OK,'' indicating a conversational tone. The name is spoken with emphasis on the syllable ``Szechuan'' and a slightly elongated vowel sound, suggesting it is a proper noun.}
\casefield{Predicted Answer (Query B):}{B. Szechuan Dragon}
\end{casebox}

\begin{casebox}{Case 1b: Query-Oriented Aspect Selection (Perceiver-blind setting)}
\casefield{Speech:}{Single-speaker utterance (``I see the problem now'')}
\casefield{Query A:}{What is the speaker's gender and speaking rate?}
\casefield{Ground Truth (Query A):}{A young female speaker with a slow speaking rate}
\casefield{Selected Aspects (Query A):}{6 (Speaker Traits)}
\casefield{Description (Query A):}{A young female speaker with a high-pitched voice delivers the utterance ``I see the problem now'' at a slow speaking rate, with clear articulation and natural emotional expression, maintaining a steady rhythm and moderate intonation throughout.}
\casefield{Predicted Answer (Query A):}{A young female speaker with a slow speaking rate}
\casebreak
\casefield{Query B:}{What is emphasized by the stress in this sentence?}
\casefield{Ground Truth (Query B):}{The specific issue being discussed}
\casefield{Selected Aspects (Query B):}{1 (Lexical \& Semantic Content), 4 (Prosody \& Delivery)}
\casefield{Description (Query B):}{A young female speaker delivers the utterance ``I see the problem now'' with a slow, deliberate pace, clear articulation, and a rising intonation on ``the problem,'' followed by a brief pause before ``now,'' which is spoken with a steady, confident tone.}
\casefield{Predicted Answer (Query B):}{The specific issue being discussed}
\end{casebox}

\textbf{Analysis.}
In Case~1a, Query~A asks about the speakers' emotions, prompting the Perceiver to select aspects~3 and~4 (Emotion \& Affect and Prosody \& Delivery) and produce a speaker-wise affect profile for all four participants. In contrast, Query~B, posed on the same dialogue, focuses on lexical content. Accordingly, the Perceiver selects only aspect~1 (Lexical \& Semantic Content) and identifies ``Szechuan Dragon'' from the utterance. Case~1b exhibits the same behavior for a single-speaker utterance. For Query~A, which asks about the speaker's gender and speaking rate, the Perceiver selects aspect~6 (Speaker Traits) and describes the speaker as ``a young female'' with ``a slow speaking rate.'' For Query~B, which concerns prosodic emphasis, the Perceiver instead activates aspects~1 and~4, highlighting the emphasis on ``the problem'' rather than the speaker's identity. These examples demonstrate that the Perceiver dynamically selects perceptual aspects according to the information required by the query, rather than relying on a fixed perception strategy, regardless of whether candidate answer options are provided.

\subsection{Comparison with Implicit and Query-Agnostic Perception}
\label{app:case-study-comparison}

The following examples compare PERE with an implicit direct-response SLM and a query-agnostic captioning baseline on the same samples, under the MCQ and perceiver-blind settings respectively.

\begin{casebox}{Case 2a: Comparison with Baselines (MCQ setting)}
\casefield{Speech:}{Single-speaker utterance (``I see the problem now'')}
\casefield{Query:}{What is emphasized by the stress in this sentence?}
\caseoptions{Options:}{A. The specific issue being discussed\par
B. The timing of the problem\par
C. The realization or understanding\par
D. The solution has been found}
\casefield{Ground Truth:}{A. The specific issue being discussed}
\casefield{Implicit Perception (Qwen2.5-Omni-7B):}{}
\casefieldindent{Predicted Answer:}{C. The realization or understanding}
\casefield{Query-Agnostic Perception (Generic Caption + Reasoner):}{}
\casefieldindent{Generic Caption:}{The audio clip begins with a brief, low-frequency thump, likely caused by the microphone being handled or bumped, immediately followed by a soft, low-pitched inhalation as the speaker prepares to speak. The recording environment is acoustically dry and intimate, with no background noise, reverberation, or environmental sounds, indicating a small, well-dampened room and close microphone placement. The speaker, a young adult female with a General American English accent, delivers the phrase ``I see the problem now'' in a slow, deliberate, and contemplative manner. Her voice is soft, breathy, and low-pitched, with a gentle, downward inflection on ``now'' that conveys a sense of resignation and quiet realization. The phrase is articulated clearly, with the word ``the'' pronounced with a voiced dental fricative, and the overall delivery is marked by a subtle, melancholic tone. The recording is of high fidelity, with no distortion, clipping, or electronic artifacts, and the only audible sounds are the speaker's voice and the initial thump. The clip ends abruptly after the final word, with no fade-out or lingering sound.\par
In summary, the audio presents a solitary, emotionally nuanced moment: a young woman, in a quiet and private setting, softly acknowledges a realization with a tone of resignation and introspection. The technical and acoustic qualities reinforce the sense of intimacy and emotional weight, suggesting the recording is intended for personal reflection or as a candid, unembellished expression of thought.}
\casefieldindent{Predicted Answer:}{C. The realization or understanding}
\casefield{Query-Oriented and Reasoning-Aware Perception (PERE):}{}
\casefieldindent{Selected Aspects:}{1 (Lexical \& Semantic Content), 4 (Prosody \& Delivery)}
\casefieldindent{Description:}{A young female speaker with a high-pitched, normal-volume voice delivers the utterance ``I see the problem now'' at a natural pace, emphasizing the phrase ``the problem'' with clear stress and a slight pause before it.}
\casefieldindent{Predicted Answer:}{A. The specific issue being discussed}
\end{casebox}

\begin{casebox}{Case 2b: Comparison with Baselines (Perceiver-blind setting)}
\casefield{Speech:}{Single-speaker utterance (``The first successful organ transplant was \ldots'')}
\casefield{Query:}{What organ was transplanted in the procedure mentioned by the speaker?}
\casefield{Ground Truth:}{Kidney}
\casefield{Implicit Perception (Qwen2.5-Omni-7B):}{}
\casefieldindent{Predicted Answer:}{The speaker did not specify which organ was transplanted.}
\casefield{Query-Agnostic Perception (Generic Caption + Reasoner):}{}
\casefieldindent{Generic Caption:}{The audio clip begins with a single female speaker, whose voice is clear, steady, and delivered in a neutral, professional tone. She speaks in standard American English, with no regional accent, and her articulation is precise and formal, suggesting a prepared statement. The speaker states, ``The first successful organ transplant was a breathtaking achievement in medical history.'' Her delivery is measured and evenly paced, with a slight emphasis on the word ``breathtaking,'' which is pronounced with a subtle upward inflection, conveying a sense of awe and significance. The phrase ``in medical history'' is spoken with a slightly lower pitch, marking the conclusion of the statement. The recording is of high fidelity, with no background noise, music, or environmental sounds, and the voice is centered in the stereo field, indicating a close-mic setup in a controlled, acoustically treated environment. The audio ends abruptly, with no fade-out or trailing silence, suggesting it is an excerpt from a longer recording.\par
In summary, the clip features a professionally recorded, high-quality excerpt of a female speaker delivering a concise, formal statement about the historical significance of the first successful organ transplant. The delivery is neutral and precise, with a subtle emotional emphasis on the word ``breathtaking,'' and the absence of any background or environmental sounds underscores the controlled, studio-like setting. The content and style suggest the audio is intended for educational, documentary, or broadcast purposes, and the abrupt ending indicates it is a segment from a larger production.}
\casefieldindent{Predicted Answer:}{Liver}
\casefield{Query-Oriented and Reasoning-Aware Perception (PERE):}{}
\casefieldindent{Selected Aspects:}{1 (Lexical \& Semantic Content), 2 (Intent \& Pragmatics)}
\casefieldindent{Description:}{The speaker states, ``The first successful organ transplant was a breathtaking achievement in medical history.'' The utterance focuses on a landmark ``organ transplant'' procedure but does not name the organ explicitly. The speaker highlights the historical significance of this pioneering transplant as a major milestone in medicine, framing the procedure itself as the focal referent of the statement.}
\casefieldindent{Predicted Answer:}{Kidney}
\end{casebox}

\textbf{Analysis.}
In Case~2a, both the implicit SLM and the query-agnostic baseline predict option~C (``The realization or understanding''), likely due to the phrase ``I see \ldots\ now,'' which suggests a moment of realization. Moreover, the generic caption emphasizes the recording environment and overall delivery but fails to identify the prosodic stress on ``the problem,'' which is crucial for answering the query. In contrast, PERE selects aspects~1 and~4 and explicitly highlights ``the problem'' as the stressed constituent in its description, enabling the Reasoner to correctly select option~A. In Case~2b, the answer is not explicitly stated in the speech and instead requires reasoning based on background knowledge. The implicit SLM refuses to answer, stating that the speaker did not specify which organ was transplanted. The generic caption summarizes the utterance but also includes a substantial amount of query-irrelevant information, which misleads the Reasoner into making an incorrect inference. In contrast, PERE generates a focused description centered on the key phrase ``organ transplant,'' providing the critical evidence needed for the Reasoner to infer the correct answer, ``Kidney.'' These examples demonstrate that query-oriented and reasoning-aware descriptions provide more task-relevant evidence than implicit responses or query-agnostic captions, particularly when the answer depends on combining speech content with external knowledge rather than relying solely on information explicitly stated in the speech.

\subsection{Error Analysis}
\label{app:case-study-error}

The following examples present failure cases in which an incomplete or incorrect perception output prevents the Reasoner from arriving at the correct answer.

\begin{casebox}{Case 3a: Perception Error Propagation (MCQ setting)}
\casefield{Speech:}{Multi-speaker conversational dialogue (four speakers)}
\casefield{Query:}{How many speakers are speaking in this conversation?}
\caseoptions{Options:}{A. one\par
B. two\par
C. four\par
D. three}
\casefield{Ground Truth:}{C. four}
\casefield{Selected Aspects:}{1 (Lexical \& Semantic Content)}
\casefield{Description:}{A male speaker delivers the utterance ``What? You're coming on to the entire room!'' followed by a brief pause and a shift to a female speaker saying ``I'm Chandler'' and ``I'm Marjorie'', indicating two distinct speakers with different vocal characteristics and turns in the conversation.}
\casefield{Predicted Answer:}{B. two}
\casefield{Failure Cause:}{The Perceiver describes only two speakers and omits the remaining participants; the Reasoner cannot recover the correct count from the incomplete description.}
\end{casebox}

\begin{casebox}{Case 3b: Perception Error Propagation (Perceiver-blind setting)}
\casefield{Speech:}{Multi-speaker conversational dialogue (four speakers)}
\casefield{Query:}{How many speakers are speaking in this conversation?}
\casefield{Ground Truth:}{four}
\casefield{Selected Aspects:}{1 (Lexical \& Semantic Content)}
\casefield{Description:}{A young female speaker delivers the lines ``What? You're coming on to the entire room'' and ``I'm Chandler'', followed by a male speaker saying ``I'm Marjorie'' and ``I talk in my sleep'', indicating two distinct voices with clear vocal differences.}
\casefield{Predicted Answer:}{two}
\casefield{Failure Cause:}{The Perceiver collapses a multi-speaker exchange into a two-speaker interaction; once this under-count is written into the description, the Reasoner has no basis for inferring additional participants.}
\end{casebox}

\textbf{Analysis.}
In Case~3a, the Perceiver's description includes only a male speaker and a female speaker while omitting the other two participants in the four-speaker dialogue. Given this incomplete description, the Reasoner reasonably predicts option~B (``two''), whereas the ground-truth answer is option~C (``four''). In Case~3b on the same dialogue under the perceiver-blind setting, the Perceiver similarly collapses the interaction into two voices and the Reasoner consequently reports ``two'' instead of the correct count of ``four''. In both cases, the error stems from incomplete perception rather than incorrect downstream reasoning: the Perceiver produces an inaccurate description, and the Reasoner has no textual basis to infer additional speakers or to verify or correct the Perceiver’s output, as it operates solely on the generated text. This modular design makes the failure readily interpretable by directly comparing the Perceiver's description with the underlying speech content.

\section{Limitations}
\label{app:limitations}

PERE is currently designed for speech understanding and may not generalize directly to other audio modalities such as music or environmental sounds, where the perception aspect taxonomy would need to be redefined. As a modular framework, PERE requires sequential inference by both the Perceiver and the Reasoner, resulting in higher latency and memory consumption compared with end-to-end SLMs. In addition, our training corpus is derived from a single source dataset and remains relatively limited in scale. Finally, since the Reasoner operates solely on the description produced by the Perceiver, errors or omissions in perception may propagate to the final response and cannot be corrected by downstream reasoning.

\section{The Use of Large Language Models}
\label{app:llm-use}

Large language models were employed exclusively as auxiliary tools to edit and polish text written by the authors. Their usage was limited to improving clarity, grammar, and style of expression. No part of the research ideation, methodology, analysis, or results relied on LLMs.

\end{document}